\documentclass[10pt]{article}
\usepackage[preprint]{tmlr}

\usepackage[hidelinks]{hyperref}
\hypersetup{
  pdftitle={The System--Specification Alignment Problem: Forming, Assessing, and Warranting Competence in Artificial Agents},
  pdfauthor={Kobe Knowles, Michael Witbrock, Gillian Dobbie}}
\usepackage{amsmath}
\usepackage{booktabs}
\usepackage{array}
\usepackage{graphicx}
\usepackage[tableposition=top]{caption}

\newcolumntype{L}[1]{>{\raggedright\arraybackslash}p{#1}}
\newcommand{\est}[3]{\begin{tabular}[t]{@{}r@{}}#1\\\footnotesize[#2,\,#3]\end{tabular}}


\usepackage{tikz}
\usetikzlibrary{arrows.meta,calc}

\title{The System--Specification Alignment Problem: Forming, Assessing, and Warranting Competence in Artificial Agents}

\author{\name Kobe Knowles \email kobe.knowles@auckland.ac.nz \\
      \addr NAOInstitute\\
      University of Auckland
      \AND
      \name Michael Witbrock \email m.witbrock@auckland.ac.nz \\
      \addr NAOInstitute\\
      University of Auckland
      \AND
      \name Gillian Dobbie \email g.dobbie@auckland.ac.nz\\
      \addr NAOInstitute\\
      University of Auckland}

\begin{document}

\maketitle

\begin{abstract}

    An artificial agent acquires competence through the entire system that forms it, and the evidence for that competence depends on the same system. We introduce the \textit{System--Specification Alignment Problem} (SSAP) as a constructive design problem: given an intended competence and the conditions under which it must hold, design and iteratively revise the entire system---from environment and learning procedure to assessment---so that it forms agents with that competence and provides evidence warranting claims about what they acquired. Three requirements govern that evidence: \textit{Form} reports what formation produces across independent runs, \textit{Assess} tests each interpretation of a measurement against rival explanations, and \textit{Warrant} limits each claim to what those interpretations support. Because the system is built in rounds, one principle governs redesign: evidence that informs a design choice becomes part of formation, so the claim that follows is tested on new evidence. We work one example, exact integer arithmetic, which agents learn by imitating a teacher in a two-dimensional workspace that they see through a limited field of view. Agents trained on operands of up to 5 digits reach an accuracy of at least \(0.986\) at those lengths on addition, subtraction, and multiplication, but \(0.850\) on division; they lose accuracy at 6 digits and fail by 8, so no claim extends beyond 5 digits. Diagnosing the decline on longer addition and subtraction problems guides a redesign of the forming system---narrowing the field of view---tested on fresh runs, fresh problems, a control for learning rate and training amount, and an unseen holdout. At 12 digits, where the original system scores zero, the redesigned system retains accuracy of at least \(0.837\) on addition and \(0.746\) on subtraction, while recorded action traces narrow the hypothesised mechanism for a subsequent round.

\end{abstract}

\section{Introduction}
\label{sec:introduction}

    An artificial agent acquires competence through the entire system that forms it. The environment and interface determine what it observes and can do \citep{hill2020environmental, yang2024swe}, the architecture limits what it can represent and retain \citep{laird2017standard}, and the developmental experience and learning procedure determine what it practises and how it adapts \citep{bengio2009curriculum, cangelosi2015developmental, ross2011reduction}. Forming an intended competence therefore requires choosing these components together, along with an assessment able to show what was acquired. We call the entire process that produces an agent its \emph{formation}: training, together with every choice that fixes the resulting agent, such as the stopping rule.

    Evidence belongs within this design problem for two reasons. First, a high score does not establish the intended competence: models can exploit spurious cues without learning the intended relation, and models with equal benchmark scores can diverge outside the evaluated conditions \citep{geirhos2020shortcut, damour2020underspecification}. Validity theory therefore separates a score from its interpretation and asks for support at each step from observed behaviour to a broader claim \citep{cronbach1955construct, messick1995validity, kane2013validating}. Second, one trained model does not describe the procedure that produced it: randomness in initialisation, sampling, optimisation, and hardware makes repeated runs of a fixed procedure yield different agents \citep{henderson2018deep, summers2021nondeterminism}, so claims about a procedure need evidence across runs \citep{bouthillier2021accounting}.

    These lines of work are often applied one at a time, to a system whose design is already fixed, yet a claim about a formed competence depends on the forming system and the assessment together. What a score means depends on the forming system: a high score can reflect memorisation only if the test items appeared in training, and a size-specific shortcut only if the test stays within the input sizes met in training. How far a result describes the procedure depends on formation choices that reports often leave as implementation detail, such as the stopping rule and the selection of a \emph{checkpoint}, a stored copy of the agent's parameters \citep{henderson2018deep, agarwal2021deep}. When assessment results prompt a redesign, they become part of formation, so the redesigned system's claims need evidence that played no part in the change \citep{cawley2010over, dwork2015reusable}. Forming a competence and evidencing it are therefore one design problem, over the entire system.

    We formulate this constructive design problem as the \textit{System--Specification Alignment Problem} (SSAP). A \emph{specification} states an intended competence and the conditions under which it must hold; rather than taking a trained agent as fixed, the designer constructs and revises a system that forms agents with that competence and provides evidence of what they acquired. Three requirements govern the evidence (Section~\ref{sec:ssap}): \textit{Form}, what formation produces across runs; \textit{Assess}, which interpretations the measurements support; and \textit{Warrant}, which claims those interpretations justify. Like other design problems, the SSAP is solved in rounds: a candidate system forms agents, the agents are assessed, and the evidence guides the next candidate. Alignment here holds between a system and its specification, as in constructive alignment in education \citep{biggs1996enhancing}; it concerns neither the fit between an agent and its users \citep{terry2023interactive} nor the objective that an agent pursues \citep{shah2022goal, skalse2022reward}.

    We work one example of the problem, exact integer arithmetic, which offers unambiguous answers, intermediate work that can be inspected, and difficulty that scales with operand length. Neural networks can generalise across lengths under specialised architectures, representations, and supervision \citep{mcleish2024abacus, papazov2025exact}, yet results remain sensitive to how they are trained and evaluated \citep{price2016extensions, lee2024teaching}. We train separate agents for addition, subtraction, multiplication, and division in an editable two-dimensional workspace, on operands of at most 5 digits, and test them on operands of up to 12. An agent sees only the cells around its position, its field of view; it moves over the workspace, writes digits, and submits an answer, and it learns by imitating a teacher that writes out a standard procedure for each operation. Training on operands of up to 5 digits does not distinguish a general procedure from shortcuts tied to those digit positions, so testing on longer operands checks whether accuracy holds where position-specific rules fail \citep{anil2022length}.

    The example exercises the requirements on a system that falls short of its specification. Accuracy at the lengths met in training is at least \(0.986\) on addition, subtraction, and multiplication, but \(0.850\) on division; it falls at 6 digits and is near zero by 8, so no claim about the first agents extends beyond 5 digits. Comparing accuracy by length with the teacher's demonstrations then suggests why accuracy declines on addition and subtraction, and a redesign and a control experiment test that hypothesis on new runs and new problems: a smaller field of view is more accurate at greater lengths, at both learning rates tried and on operands of up to 12 digits. The agents' own actions then contradict part of the hypothesis and narrow the rest, yielding a sharper hypothesis to test on fresh evidence in a subsequent round.

    This work makes two contributions. First, it argues that forming a competence and evidencing it are one constructive design problem, the SSAP, and states that problem with three requirements on evidence and one principle for the use of evidence as a design is revised. Second, it works one example from environment to assessment, in which diagnostic evidence guides a redesign of the forming system that extends competence beyond the training lengths, while the requirements bound the claims and the principle fixes which evidence can test the redesign.

\section{Related Work}
\label{sec:related-work}

    The SSAP draws on three lines of work that address parts of forming and evidencing competence: validity and competence claims (Section~\ref{subsec:related-validity}), repeated-run methodology and independent evidence (Section~\ref{subsec:related-formation}), and agent-forming systems and algorithmic generalisation (Section~\ref{subsec:related-system-design}). Section~\ref{subsec:related-combination} states what each line holds fixed and what the SSAP combines.

    \subsection{Validity and Competence Claims}
    \label{subsec:related-validity}

        Validity theory separates an observation from the construct, the unobserved ability, that it is taken to represent \citep{cronbach1955construct, messick1995validity, kane2013validating}. Evidence-Centered Design links competency models, observable behaviours, and diagnostic tasks in one chain of evidence \citep{mislevy2003structure, arieliattali2019expanded, kubsch2022ecd4lpa}. Recent frameworks for machine-learning evaluation draw on these distinctions between constructs, instruments, metrics, and claims \citep{jacobs2021measurement, chouldechova2024shared, salaudeen2025measurement, wallach2025evaluating, binette2024estimands, freiesleben2025benchmarking}, and benchmark audits find underspecified constructs, narrow coverage, and strategies that satisfy tasks without the intended competence \citep{bean2025measuring, eriksson2025can, shao2026protocol}. Reporting guidance calls for results disaggregated by condition and for comparisons that account for cost \citep{burnell2023rethink, kapoor2024ai}.

    \subsection{Repeated Runs and Independent Evidence}
    \label{subsec:related-formation}

        Repeated-run methodology makes the independent run the unit of evidence about a training procedure: a fully specified algorithm produces a population of agents, observed through independent runs \citep{patterson2024empirical, bouthillier2021accounting, agarwal2021deep}. The best of several runs suits a claim about what an architecture can learn \citep{deletang2023neural}, and the budget of a hyperparameter search shows how much search a result rests on \citep{dodge2019show}.

        How evidence is used limits what it can support. Selecting models or checkpoints on noisy metrics inflates estimates of generalisation \citep{cawley2010over}, and reusing held-out data adaptively weakens its statistical guarantees \citep{dwork2015reusable}. New test sets, drawn to match an earlier one or to shift from it, show that findings depend on how the data were constructed \citep{recht2019imagenet, koh2021wilds}, and inferences validated separately need not hold in combination across systems, populations, or assumptions \citep{reynolds2026projectibility}. The SSAP gathers these results into one principle for the use of evidence as a design is revised (Section~\ref{subsec:ssap-evidence}).

    \subsection{Agent-Forming Systems and Algorithmic Generalisation}
    \label{subsec:related-system-design}

        Most prior work improves one component of an agent-forming system at a time. Curricula set the content, order, and pace of experience \citep{bengio2009curriculum, narvekar2020curriculum, portelas2020automatic}; environmental variation supports systematic generalisation \citep{tobin2017domain, hill2020environmental}; the tools and interface around a model change its measured performance with the model held fixed \citep{yang2024swe, wijk2025rebench}; cognitive architectures integrate representation, memory, and control \citep{knowles2024proposal, langley2009cognitive, laird2017standard}; and supervision of the process guides multi-step execution \citep{uesato2022solving, lightman2024verify, hu2023thought, yang2022chain, wei2022cot}. The SSAP designs the components together for a declared competence.

        Algorithmic generalisation concerns performance beyond the sizes or structures seen in training \citep{anil2022length, velivckovic2021neural, zhou2024rasp}. Strong performance within the training range can coexist with failure on unfamiliar compositions, greater computational depth, or larger sizes \citep{lake2018generalization, hupkes2020compositionality, dziri2024faith, velickovic2022clrs}; length generalisation can succeed in some runs of a fixed procedure and fail in others \citep{zhou2024transformers}; and learned arithmetic remains sensitive to operand length, format, positional representation, and tokenisation \citep{testolin2024can, lee2024teaching, mcleish2024abacus, shen2023positional, singh2024tokenization}.

        Editable workspaces and written demonstrations have precedents. Neural Programmer-Interpreters learn addition on a two-dimensional scratchpad \citep{reed2015neural}, controllers that read and write a tape or grid learn multi-digit addition from examples \citep{zaremba2016learning}, and external scratchpads improve the acquisition of multi-step procedures \citep{nye2021scratchpad}. \citet{papazov2025exact} obtain exact length generalisation for addition and multiplication with a differentiable finite-state controller that sees one cell of an unbounded grid at a time and imitates an expert's writes and moves, and \citet{recchia2021teaching} fine-tunes a language model on demonstrations of long division to compute remainders (the modulo operation). \citet{price2016extensions} show that high accuracy on random inputs can mask failure on structured inputs across repeated training runs of the Neural GPU. Our example uses repeated runs, structurally targeted problems, traces of intermediate work \citep{gritta2026process}, and held-out assessment together, in one evidential argument.

    \subsection{What the SSAP Combines}
    \label{subsec:related-combination}

        Each line of work above holds part of the problem fixed. Measurement frameworks for machine learning interpret the scores of a given model \citep{wallach2025evaluating, salaudeen2025measurement}, and Evidence-Centered Design designs the assessment rather than the process that forms the learner \citep{mislevy2003structure}. Constructive alignment designs teaching and assessment together for intended outcomes \citep{biggs1996enhancing}, but for human learners, without a notion of re-running formation to estimate variation across runs. Repeated-run methodology measures variation across runs and takes the meaning of the metric as given \citep{bouthillier2021accounting, agarwal2021deep}. The Assurance of Machine Learning in Autonomous Systems framework connects safety requirements, training, and verification in an assurance case, a structured argument from evidence to a claim about one deployed model \citep{hawkins2021amlas}. Work on agent-forming systems improves one component against an assessment held fixed (Section~\ref{subsec:related-system-design}).

        The SSAP takes the position of a designer who constructs and revises both formation and assessment across rounds. Section~\ref{sec:ssap} states the requirements that follow from that position.

\section{The System--Specification Alignment Problem}
\label{sec:ssap}

    \begin{figure}[t]
    \centering
\begin{tikzpicture}[
    >=stealth,
    font=\small,
    box/.style={draw, rounded corners=2pt, align=center, inner sep=4pt, minimum height=9mm},
    req/.style={box, fill=black!6, minimum width=24mm},
    lab/.style={font=\footnotesize, align=left}]
    \node[box] (spec)   at (1.3,0)  {Specification\\\(\mathcal S^{\star}=\langle K^{\star},\Gamma\rangle\)};
    \node[box] (form)   at (5.5,0)  {Forming system\\\(\Sigma_{\mathrm{form}}\)};
    \node[box] (assess) at (11.0,0) {Assessing system\\\(\Sigma_{\mathrm{assess}}\)};
    \draw[dashed, rounded corners=3pt] (3.9,-0.8) rectangle (12.7,0.8);
    \node[font=\footnotesize] at (8.3,1.05) {Complete system \(\Sigma\)};
    \node[box] (claims) at (1.3,-2.6)  {Claims\\{\footnotesize target, scope,}\\{\footnotesize competence link}};
    \node[req] (W)      at (5.5,-2.6)  {\textit{Warrant}\\{\footnotesize limit each claim}};
    \node[req] (A)      at (8.25,-2.6) {\textit{Assess}\\{\footnotesize test rival}\\{\footnotesize explanations}};
    \node[req] (F)      at (11.0,-2.6) {\textit{Form}\\{\footnotesize every run,}\\{\footnotesize variation, cost}};
    \draw[->] (spec) -- (3.9,0);
    \draw[->] (form) -- node[lab, above, align=center] {agents,} node[lab, below, align=center] {one per run} (assess);
    \draw[->] (assess) -- node[lab, right] {measurements} (F);
    \draw[->] (F) -- (A);
    \draw[->] (A) -- (W);
    \draw[->] (W) -- (claims);
    \draw[->, dashed] (W) -- node[lab, right] {redesign \(\Sigma\):\\new test evidence} (5.5,-0.8);

    \draw[<->, densely dotted] (spec) -- node[lab, right] {extent of alignment} (claims);
\end{tikzpicture}
    \caption[The SSAP as one loop]{The SSAP as one loop. A specification states a competence and its conditions. The forming system produces one agent per run, the assessing system measures the agents, and \textit{Form}, \textit{Assess}, and \textit{Warrant} turn the measurements into claims. The dotted arrow marks alignment, the extent to which the claims cover the specification. The dashed arrow marks the next round: evidence that informs its choices becomes part of formation, so its claims are tested on new evidence.}
    \label{fig:ssap-loop}
    \end{figure}
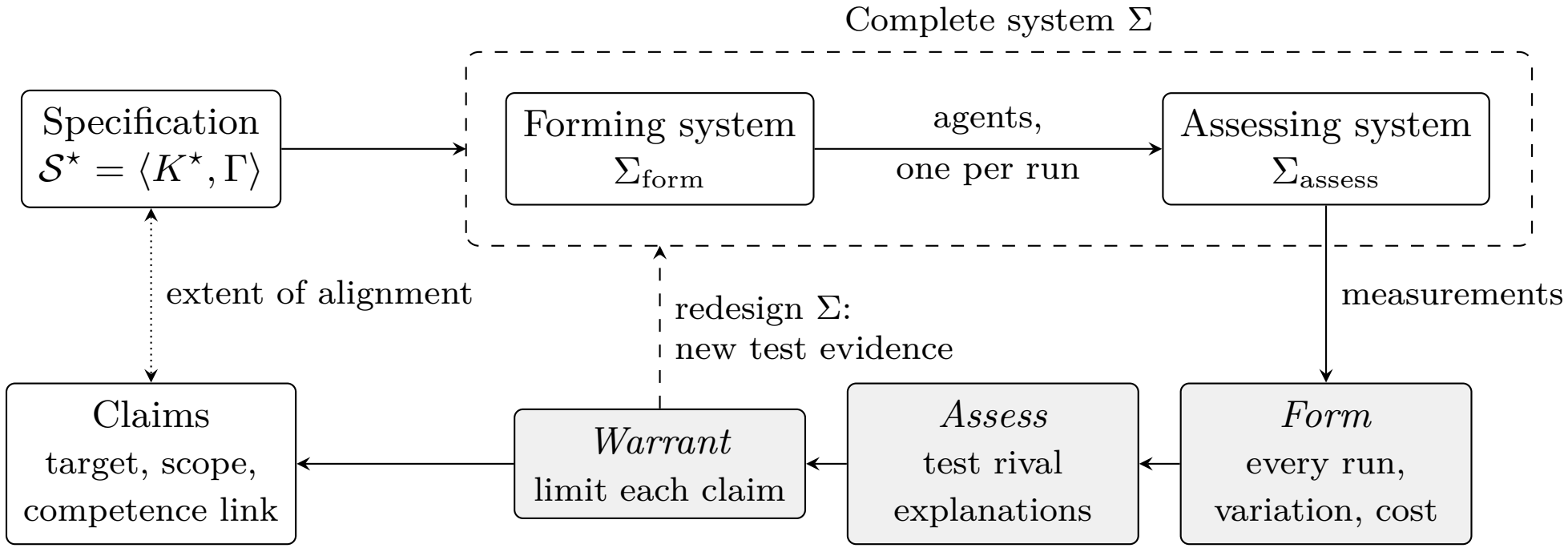

    The SSAP is a constructive design problem: given a specification, the designer constructs a forming system and an assessing system so that formed agents acquire the specified competence and the evidence warrants that claim. A system that solves the SSAP is \emph{aligned} with its specification (Figure~\ref{fig:ssap-loop}). Alignment is graded: a system is aligned as far as its warranted claims extend. Two systems are compared by the claims that they warrant and by the cost of formation.

    \subsection{Specification and Complete System}
    \label{subsec:ssap-agent-forming-and-assessment-system}

        A specification \(\mathcal S^{\star}=\langle K^{\star},\Gamma\rangle\) states what an agent should be able to do, the competence \(K^{\star}\), and where that competence should apply, the conditions \(\Gamma\), such as a range of input sizes; if \(\mathcal S^{\star}\) is poorly stated, alignment pursues the wrong target from the outset.

        The complete system \(\Sigma=\langle\Sigma_{\mathrm{form}},\Sigma_{\mathrm{assess}}\rangle\) separates what produces agents from what produces evidence about them. The forming system \(\Sigma_{\mathrm{form}}\) includes the environment and interface, the agent architecture, the training experience and its order, and the learning procedure with its budgets, stopping rule, and checkpoint selection. The assessing system \(\Sigma_{\mathrm{assess}}\) includes the test sets, the scoring rules and measures, and the analysis. The system operationalises \(K^{\star}\) as \(K_{\Sigma}\), the competence represented by its tasks, observations, actions, and measurements; whether \(K_{\Sigma}\) represents \(K^{\star}\) adequately is a question for the evidence. If the operationalisation \(K_{\Sigma}\) or the assessing system \(\Sigma_{\mathrm{assess}}\) is poorly constructed, formed agents can satisfy only a proxy without acquiring \(K^{\star}\), or the assessment can leave the gap between \(K_{\Sigma}\) and \(K^{\star}\) unexposed.

        A \emph{configuration} fixes every explicit element of \(\Sigma_{\mathrm{form}}\) and declares its sources of randomness. A \emph{run} carries out the configuration once, resampling those sources, and yields one agent \citep{bouthillier2021accounting, patterson2024empirical}.

    \subsection{Form, Assess, and Warrant}
    \label{subsec:ssap-requirements}

        Constructing a system to satisfy \(\mathcal S^{\star}\) requires knowing what formation reliably produces, what measurements actually show, and how far claims extend; three requirements govern the evidence for each.

        \subsubsection{Form}
        \label{subsec:ssap-form}

            \textit{Form} reports what formation produces: the measured performance of the agent from every run of a configuration, its variation across runs, and the cost of formation. Every run started counts. A run is excluded or resumed from a saved checkpoint only for a fault outside the configuration, such as an infrastructure failure, identified without reference to its outcome.

        \subsubsection{Assess}
        \label{subsec:ssap-assess}

            \textit{Assess} separates a measurement from its interpretation. A score is a measurement; a statement that an agent acquired \(K_{\Sigma}\) is an interpretation of it, and the same score may fit several learned processes. Following rival-explanation reasoning \citep{cronbach1955construct, campbell1963experimental}, each interpretation faces named \emph{rival explanations}: alternative processes that fit the same scores and predict a different result on further, diagnostic evidence. Recall of training items, for example, matches the intended competence on familiar items and predicts failure on unseen ones. Diagnostic evidence may come from fresh conditions, structurally targeted instances, or traces of intermediate work.

            Evidence that conflicts with a rival's prediction counts against that rival; it does not identify a unique internal algorithm. Where a rival is not ruled out, the interpretation narrows. The designer draws rivals from documented failure modes of the intended competence, and a declared set is not guaranteed to be complete.

        \subsubsection{Warrant}
        \label{subsec:ssap-warrant}

            \textit{Warrant} turns the interpretations that \textit{Assess} supports into claims, and each claim states three things. Its \emph{target} is what the claim is about: one agent, the agents that a configuration produces, or a comparison between configurations. \textit{Form} limits the target, because a claim about a configuration requires evidence across its runs. Its \emph{scope} says how far the claim extends: the conditions assessed and their ranges. No finite assessment establishes correctness on an unbounded domain. Its \emph{competence link} is the reason the supported interpretation of \(K_{\Sigma}\) bears on \(K^{\star}\) \citep{kane2013validating, reynolds2026projectibility}.

            A comparative claim concerns only the difference that its comparison isolates. When two configurations differ in more than one respect, it concerns the configurations as wholes \citep{campbell1963experimental}.

    \subsection{Rounds and the Evidence Principle}
    \label{subsec:ssap-evidence}

        The SSAP is solved in \emph{rounds}. A round fixes one or more configurations, runs them, and assesses the agents; where warranted claims fall short of \(\mathcal S^{\star}\), diagnostic evidence guides how the designer revises the forming system---and, where needed, the assessment---for the next round.

        One principle, the \emph{evidence principle}, governs the use of evidence across rounds: evidence that informs a design choice becomes part of formation, and the claim that follows is tested on evidence that informed no choice. Evidence used to select a configuration, or to control stopping or checkpoint selection, shapes which agent is produced, and its cost is formation cost \citep{cawley2010over}. Assessment evidence that prompts a redesign likewise becomes part of the redesigned configuration's formation, whose claims are then tested on new instances. A \emph{holdout} is a test set that informs no choice \citep{dwork2015reusable}; once its results inform a later choice, the claims that follow need a new one.

        The SSAP is stated for any system that can be run again and forms a competence; this work applies it in one domain. Appendix~\ref{app:ssap-records} sets out its elements for two others, a language-model agent that resolves issues in software repositories \citep{yang2024swe} and a control policy trained in simulation for a physical robot \citep{peng2018sim, tobin2017domain}, as an illustration that this work does not test. In both, the competence link must be argued, because a passed test suite and a simulated return are proxies for the intended competence, and each run and each holdout costs more than in arithmetic.

\section{A Worked Example: Exact Integer Arithmetic}
\label{sec:instance}

    We work the SSAP on one specification, exact integer arithmetic; the example shows the requirements at work in one system and does not validate them for others. The appendices give the details needed to judge each claim, and the repository (Appendix~\ref{sec:reproducibility}) holds every record and the script that produces each table and figure.

    \subsection{Specification}
    \label{sec:arithmetic-setup}

        The specification concerns addition, subtraction, multiplication, and division of two non-negative integers \(a\) and \(b\), written in base ten. Subtraction requires \(a\geq b\); division requires \(b>0\) and asks for the quotient and the remainder. For each operation \(\circ\), the intended competence \(K_\circ^{\star}\) is to produce the exact result for every valid input, by any method.

        A condition consists of a problem's operand lengths and structural features. Let \(\ell(n)\) be the number of decimal digits of \(n\). A problem's \emph{length pair} is \((\ell(a),\ell(b))\), and its \emph{operand length} is \(L=\max\{\ell(a),\ell(b)\}\). A structural feature is a property of the standard written calculation, such as a carry chain that spans the operands, as in \(99+99\), or a borrow through zero, as in \(402-7\). The problems that share a feature form a \emph{structural family}, and the study uses ten (Table~\ref{tab:structural-families}). The intended conditions \(\Gamma_\circ\) are every pair of operand lengths and combination of structural features that valid inputs realise.

        The study uses three ranges of operand length (Table~\ref{tab:arithmetic-coverage}). Training draws its problems from the \emph{formation range}. A validation set of problems in that range that training excludes controls stopping and so belongs to the forming system. Two test sets of held-out problems assess the agents: the \emph{in-range} (interpolation) test set, within the formation range, and the \emph{longer-length} (extrapolation) test set, beyond it. A holdout holds still longer problems. Each test set holds 20 problems drawn uniformly at each length pair (5 at \((2,2)\)), its \emph{uniform sample}, and 50 problems targeted at each structural family (Appendix~\ref{app:dataset-generation}).

        \begin{table}[tbp]
            \centering
            \small
            \caption[Ranges and sets of the arithmetic study]{Ranges and sets of the arithmetic study. Division entries give the lengths of the dividend \(a\) and the divisor \(b\). The validation set, the test sets, and the holdout leave out the shortest problems, with length pairs \((1,1)\), \((1,2)\), and \((2,1)\), which training may draw.}
            \label{tab:arithmetic-coverage}
            \begin{tabular}{@{}L{0.24\linewidth}L{0.12\linewidth}L{0.17\linewidth}L{0.38\linewidth}@{}}
                \toprule
                Range or set & \(+,-,\times\) & \(\div\) & Role \\
                \midrule
                Formation range
                & \(L=1\text{--}5\)
                & \(\ell(a)=1\text{--}5\)\newline
                  \(\ell(b)=1\text{--}3\)
                & Training problems, and the validation set \\
                \addlinespace
                In-range test set
                & \(L=2\text{--}5\)
                & \(\ell(a)=1\text{--}5\)\newline
                  \(\ell(b)=1\text{--}3\)
                & Testing within the formation range \\
                \addlinespace
                Longer-length test set
                & \(L=6\text{--}8\)
                & \(\ell(a)=6\text{--}8\)\newline
                  \(\ell(b)=1\text{--}4\)
                & Testing beyond the formation range \\
                \addlinespace
                Holdout
                & \(L=9\text{--}12\)
                & \(\ell(a)=9\text{--}12\)\newline
                  \(\ell(b)=1\text{--}6\)
                & A test that informs no design choice \\
                \bottomrule
            \end{tabular}
        \end{table}

    \subsection{Forming System}
    \label{sec:forming-system}

        The \emph{main configuration} fixes the reference forming system---its environment, interface, teacher, architecture, training procedure, and stopping rule---against which every later variation is compared. The environment is an editable two-dimensional workspace of cells, each empty or holding one character. In addition and subtraction, the two operands sit one above the other to the right of the operation's symbol, aligned on the ones column; the answer goes below them, and carries or borrows above (Appendix~\ref{app:arithmetic-pseudocode-and-teacher-trajectories}). The \emph{operand row}, from the symbol to the empty cell after the ones column, spans \(L+2\) cells.

        The agent sees and acts locally. It has a body, which occupies one cell, and an arm, which selects one cell for editing; both start each problem on the operation's symbol. At each step it observes its \emph{field of view}, a \(9\times9\) square of cells centred on its body (the \(9\times9\) view for short), with each cell located by its offset from the body (Figure~\ref{fig:interface}). It receives no absolute position and nothing from outside the view. Each step takes one action: \textsc{MoveBody} moves the body, and the arm with it, to a neighbouring cell; \textsc{MoveArm} moves the arm to any cell in view; \textsc{Write} and \textsc{Erase} edit the arm's cell; and \textsc{Submit} ends the problem. The same observations and actions therefore serve every operand length, and longer operands require more movement. At each step the agent may also emit an \emph{utterance}, a text of at most 14 characters that it hears at the next step, which lets it put intermediate results, such as a column's sum, into words \citep{hu2023thought, nye2021scratchpad}. A sixth action, \textsc{NoOp}, changes nothing, so that a step can only utter.

        \begin{figure}[t]
        \centering
\input{figures/workspace-cells}
\begin{tikzpicture}[x=0.021\linewidth, y=0.026\linewidth, >=to]
\wssetup
\colorlet{wsarm}{red!75!black}
\colorlet{wsfaded}{black!38}
\newcommand{\wstitle}[2]{\node[anchor=base, font=\footnotesize] at (#1,6.55) {#2};}
\newcommand{\wsview}[2]{%
  \fill[black!9] (-4.5,-4.5) rectangle (6.5,4.5);
  \fill[white] (#1-4.5,#2-4.5) rectangle (#1+4.5,#2+4.5);
  \foreach \wsi in {-4.5,-3.5,...,6.5} {\draw[black!16, line width=0.2pt] (\wsi,-4.5) -- (\wsi,4.5);}
  \foreach \wsi in {-4.5,-3.5,...,4.5} {\draw[black!16, line width=0.2pt] (-4.5,\wsi) -- (6.5,\wsi);}
  \draw[line width=0.9pt] (#1-4.5,#2-4.5) rectangle (#1+4.5,#2+4.5);
  \foreach \wsi in {-4,-2,...,4} {\node[anchor=base, inner sep=0pt, font=\tiny] at (#1+\wsi,4.85) {\(\wsi\)};}}
\newcommand{\wsoffsets}[3]{%
  \foreach \wsi in {-4,-2,...,4} {\node[anchor=base, inner sep=0pt, font=\tiny] at ([yshift=-\dimexpr\wshalfdigit*3/5\relax] #1,\wsi) {\(\wsi\)};}
  \node[anchor=base, inner sep=0pt, font=\tiny] at (#1,4.85) {\(\Delta y\)};
  \node[anchor=base #2, inner sep=0pt, font=\tiny] at (#3,4.85) {\(\Delta x\)};}
\newcommand{\wsA}[2]{\draw[wsarm, line width=0.8pt] (#1-0.36,#2-0.36) rectangle (#1+0.36,#2+0.36);}
\begin{scope}[shift={(6.2,0)}]
  \wstitle{1}{(a) At the start}
  \wsview{0}{0}
  \wsoffsets{-5.3}{west}{4.9}
  \wsPs{1}{1}{1,2,3,4} \wsglyph[text=wsfaded]{5}{1}{5}
  \wsP{0}{0}{+} \wsPs{3}{0}{6,7} \wsglyph[text=wsfaded]{5}{0}{8}
  \wsLs{0}{-1}{5} \draw[wsfaded, line width=0.5pt] (4.5,-1) -- (5.5,-1);
  \wsB{0}{0} \wsA{0}{0}
\end{scope}
\begin{scope}[shift={(18.2,0)}]
  \wstitle{1}{(b) After the first write}
  \wsview{2}{0}
  \wsoffsets{7.3}{east}{-2.9}
  \wsPs{1}{1}{1,2,3,4,5}
  \wsP{0}{0}{+} \wsPs{3}{0}{6,7,8}
  \wsLs{0}{-1}{6}
  \wsW{5}{-2}{3}
  \wsB{2}{0} \wsA{5}{-2}
  \draw[->, wsfaded, line width=0.5pt] (0.42,0) -- (0.98,0);
  \draw[->, wsfaded, line width=0.5pt] (1.0,0) -- (1.48,0);
  \draw[->, wsarm, line width=0.5pt] (2.42,-0.3) -- (4.58,-1.74);
\end{scope}
\begin{scope}[shift={(2.2,-5.75)}]
  \newcommand{\wskeytext}[2]{\node[anchor=base west, inner sep=0pt, font=\footnotesize] at ([yshift=-\wshalfdigit] #1,0) {#2};}
  \wsB{0}{0} \wskeytext{0.9}{body}
  \wsA{4.6}{0} \wskeytext{5.4}{arm}
  \draw[line width=0.9pt] (8.3,-0.4) rectangle (9.3,0.4); \wskeytext{9.8}{field of view}
  \fill[black!9] (16.2,-0.4) rectangle (17.2,0.4); \draw[black!16, line width=0.2pt] (16.2,-0.4) rectangle (17.2,0.4);
  \wskeytext{17.7}{out of view}
\end{scope}
\wstitle{37.2}{(c) Actions}
\node[anchor=north west, inner sep=0pt, font=\footnotesize, text width=0.42\linewidth] at (27.3,4.9) {%
  \renewcommand{\arraystretch}{1.12}%
  \begin{tabular}{@{}l@{\hspace{0.7em}}L{0.6\linewidth}@{}}
  \textsc{MoveBody}\((e)\) & body and arm to a neighbouring cell \\
  \textsc{MoveArm}\((\Delta)\) & arm to any cell in view \\
  \textsc{Write}\((c)\) & character \(c\) at the arm \\
  \textsc{Erase} & empties the arm's cell \\
  \textsc{Submit} & ends the problem \\
  \textsc{NoOp} & no change \\[2pt]
  Utterance & at most 14 characters, heard at the next step \\
  \end{tabular}};
\end{tikzpicture}
        \caption[The agent's view and actions]{The agent's view and actions, on \(12345+678\) under the \(9\times9\) field of view. The agent observes only the cells inside the outline, each by its offset \((\Delta x,\Delta y)\) from the body. (a) At the start, the body and the arm are on the operation's symbol, and the end of the operand row is out of view. (b) After two \textsc{MoveBody} steps to the right, the row is in view; the arm has moved to the ones column of the answer row, at offset \((3,-2)\), and written a digit. (c) The actions, one per step; \(e\) is one of the eight directions, and \(\Delta=(\Delta x,\Delta y)\) is the offset of the chosen cell.}
        \label{fig:interface}
        \end{figure}

        The agent learns from a deterministic teacher that carries out one written procedure per operation, the \emph{taught procedure}: column addition with carries, column subtraction with borrows, long multiplication, and long division. The teacher acts through the agent's interface and uses only cells that are in view or that it has just read, so it relies on no information that the agent lacks; to reach a cell out of view, it walks with \textsc{MoveBody} until the cell enters view. Its trajectory on one problem is a \emph{demonstration}.

        The agent is a recurrent network of about \(1.9\) million parameters, trained from scratch by imitation (Appendix~\ref{app:agent-architecture-full-details}). A convolutional encoder reads the cells in view, a working memory of 16 latent vectors is updated at every step as in a Perceiver \citep{jaegle2021perceiver, rogers2026recurrence}, and a history buffer holds the last 16 changed views and heard utterances.

        Training supervises every step of a demonstration. At every step, the agent's targets are the teacher's action \citep{bain1995framework} and the teacher's utterance \citep{hu2023thought}. Training problems are newly drawn at every operand length of the formation range from the start, and each demonstration is cut into windows of 40 steps that start from empty memory (Appendix~\ref{app:system-and-training-specification}).

        One rule ends formation and selects the agent. When tested, an agent acts alone with fixed parameters and hears its own utterances, and it \emph{solves} a problem when it submits the exact answer within a step limit of \(1.5\) times the steps of the teacher's demonstration. After every \(4{,}000\) training problems, the agent is tested on the validation set. Formation ends when it solves every validation problem, when \(30{,}000\) problems pass without improvement, or at \(200{,}000\) problems, and the checkpoint with the highest validation accuracy becomes the agent.

    \subsection{Assessing System}
    \label{subsec:assessment-system}

        Two measures assess an agent, and a third records what it cost (Appendix~\ref{app:analysis}). \emph{Accuracy} is the share of problems solved, averaged with equal weight over the length pairs of a test set's uniform sample; accuracy at operand length \(L\) averages the pairs whose longer operand has \(L\) digits, and \emph{in-range} and \emph{longer-length accuracy} are accuracy on the two test sets. Because the score checks the exact result that \(K_\circ^{\star}\) requires, accuracy has a direct competence link, narrowed only by the interface and the step limit; in the baseline, doubling the step limit moves none of the 18 accuracies checked by more than \(0.05\) (Appendix~\ref{app:shortcuts}). \emph{Teacher agreement} is the share of the successive states of the teacher's written work that the agent's workspace reproduces, reported on solved problems; it shows whether the agent's written work matches the taught procedure's. Cost is counted in \emph{processed steps}, the demonstration steps computed in training, and in GPU-hours.

        Uncertainty about a configuration comes from the variation across its runs on a fixed test set. Intervals are therefore \(95\%\) confidence intervals from Student's \(t\) distribution (\(t\)-intervals) over its runs, and two configurations are compared over pairs of runs that share a random seed.

        One rule decides how far a claim extends. Accuracy \emph{holds} against a reference when the interval for their difference lies above \(-\delta\), with \(\delta=0.05\), one problem in a sample of 20: the accuracy is then shown to fall no more than \(\delta\) below the reference. The scope of an accuracy claim extends through each successive operand length at which accuracy holds against in-range accuracy. We also count the runs whose in-range accuracy reaches \(0.99\), which we take to indicate near-exact calculation; mean in-range accuracy holds against \(0.99\) when its interval lies above \(0.94\).

        Table~\ref{tab:substitute-evidence} sets out the interpretations of these measures, the rival explanation that each faces, and what the evidence of Section~\ref{sec:results} decides.

        \begin{table}[tbp]
        \centering
        \footnotesize
        \caption[Interpretations and their rival explanations]{Interpretations of the measures and the rival explanation that each faces. The third row's rival is the hypothesis that the first results suggested (Section~\ref{subsec:results-account}). Outcomes are the main configuration's, except in the third row, which compares fields of view.}
        \label{tab:substitute-evidence}
        \begin{tabular}{@{}L{0.17\linewidth}L{0.27\linewidth}L{0.22\linewidth}L{0.24\linewidth}@{}}
        \toprule
        Interpretation & Rival explanation and its prediction & Diagnostic evidence & Outcome \\
        \midrule
        Solves unseen problems
        & Recall of training problems; accuracy falls on unseen problems
        & In-range accuracy on held-out problems, against \(0.99\)
        & Evidence counts against the rival on addition, subtraction, and multiplication; division reaches \(0.850\) \\
        \addlinespace
        Accuracy holds on longer problems
        & Rules tied to the digit positions seen in training; accuracy falls when more positions are needed
        & Accuracy by operand length, against in-range accuracy
        & Rival not ruled out; claims stop at \(L\leq5\) \\
        \addlinespace
        Accuracy holds on longer problems
        & A competence limited to the body movement that the demonstrations contain; accuracy falls where a solution needs more
        & Fields of view whose demonstrations differ in movement
        & Predictions borne out; the agents' recorded actions narrow the rival, and the narrowed form is untested \\
        \addlinespace
        Accuracy holds on each structural family
        & A step of the written calculation is skipped, such as a borrow through zero
        & Accuracy on problems targeted at each family, against the uniform sample
        & Holds on 7 of 10 families \\
        \addlinespace
        Written work follows the taught procedure
        & Correct answers come from different written work
        & Teacher agreement on solved problems
        & Agreement of \(0.984\) or more on every operation's in-range uniform sample; \(0.31\) to \(0.43\) in three of 10 subtraction runs on borrowing through zero \\
        \bottomrule
        \end{tabular}
        \end{table}

    \subsection{Rounds}
    \label{subsec:rounds}

        The design ran in four rounds. A first round of pilot runs and a hyperparameter search chose the main configuration (Appendix~\ref{app:design}). The other three give the results. The \emph{baseline} runs the main configuration 10 times on each operation, and runs seven \emph{variations}---each replacing one of its choices---on the two harder operations, multiplication and division. The \emph{redesign} then runs those variations on addition and subtraction, after the baseline's decline suggests a hypothesis about why accuracy falls there (Section~\ref{subsec:results-account}). The \emph{control} crosses the field of view with the learning rate on addition and subtraction. The variations are a staged curriculum, no utterances, a \(5\times5\) and a \(13\times13\) field of view, a larger working memory, and two other ways of presenting demonstrations in training (Table~\ref{tab:search}).

        By the evidence principle, each of these three rounds is tested on newly drawn problems, and each round's new runs exclude that round's in-range test problems from training. New test problems renew the problems rather than retraining earlier configurations: the redesign and the control compare their new agents with agents reused from earlier rounds---the baseline's main-configuration agents in both rounds, and the redesign's \(5\times5\) agents in the control. Because those earlier agents were trained before the later test sets were drawn, their training could not exclude the new in-range problems; they are therefore tested on later rounds' sets only beyond the formation range, where training cannot draw (Appendix~\ref{app:dataset-generation}). The study also uses two holdouts, the first tested after the redesign and the second, of new addition and subtraction problems, after the control; each is tested only after the configurations it evaluates are fixed.

\section{Results}
\label{sec:results}

    The results report the three rounds: the baseline establishes what the main configuration acquires and where its claims stop (Section~\ref{subsec:results-form}); the redesign tests a hypothesis about its decline on addition and subtraction by varying the field of view (Section~\ref{subsec:results-account}); and the control separates the field of view from learning rate and training amount and tests the effect on the holdout lengths (Section~\ref{subsec:results-fourth-round}). Section~\ref{subsec:results-revision} then uses the agents' traces to narrow that hypothesis.

    \subsection{What the Main Configuration Acquires}
    \label{subsec:results-form}

        We account for every run in the three rounds, and the repository holds the per-run records. The baseline completed 176 runs, the redesign 140, and the control 40, plus 20 continuations of earlier runs (Section~\ref{subsec:results-fourth-round}). We excluded one baseline run for a fault outside its configuration---exhausted GPU memory---and ran it again with the same seed (Appendix~\ref{sec:reproducibility}). In the main configuration, cost differs widely across operations: one run processes over sixty times as many steps on division as on addition (Table~\ref{tab:results-main}).

        \begin{table}[tbp]
        \centering
        \small
        \caption[Results of the main configuration]{Results of the main configuration: means over 10 runs, with \(95\%\) \(t\)-intervals for accuracy. Teacher agreement is on solved problems of the in-range uniform sample. Cost is the mean for one run, in millions of processed steps (M) and in GPU-hours.}
        \label{tab:results-main}
        \begin{tabular}{@{}lrrrrrr@{}}
        \toprule
        & \multicolumn{2}{c}{Accuracy} & Runs & Teacher & \multicolumn{2}{c}{Cost per run} \\
        \cmidrule(lr){2-3}\cmidrule(l){6-7}
        Operation & In-range & Longer-length & reaching \(0.99\) & agreement & Steps (M) & GPU-h \\
        \midrule
        Addition & \est{\(0.998\)}{\(0.997\)}{\(1.000\)} & \est{\(0.516\)}{\(0.476\)}{\(0.557\)} & 10~of~10 & \(0.999\) & \(1.17\) & \(0.24\) \\
        \addlinespace[3pt]
        Subtraction & \est{\(0.986\)}{\(0.973\)}{\(0.999\)} & \est{\(0.509\)}{\(0.482\)}{\(0.535\)} & 6~of~10 & \(0.984\) & \(2.93\) & \(0.52\) \\
        \addlinespace[3pt]
        Multiplication & \est{\(0.986\)}{\(0.974\)}{\(0.998\)} & \est{\(0.105\)}{\(0.058\)}{\(0.151\)} & 5~of~10 & \(1.000\) & \(42.78\) & \(4.41\) \\
        \addlinespace[3pt]
        Division & \est{\(0.850\)}{\(0.797\)}{\(0.903\)} & \est{\(0.088\)}{\(0.058\)}{\(0.118\)} & 0~of~10 & \(0.985\) & \(74.47\) & \(7.96\) \\
        \bottomrule
        \end{tabular}
        \end{table}

        Agents solve problems that they did not train on. On addition, subtraction, and multiplication, in-range accuracy holds against \(0.99\), which counts against recall of training problems; division's is \(0.850\). Across the 10 structural families, accuracy holds on 7 (Table~\ref{tab:results-structures}); it is not shown to hold on borrowing through zero in subtraction and two families of division, zero quotients and positive quotients with zero remainder. On solved problems of the in-range uniform sample, the agents' written work matches the taught procedure's, with teacher agreement of \(0.984\) or more on every operation; only borrowing through zero departs from this pattern, where three of the 10 subtraction runs have agreement of \(0.31\) to \(0.43\), reaching correct answers through different written work.

\begin{figure}[tbp]
        \centering
        \includegraphics[width=\textwidth]{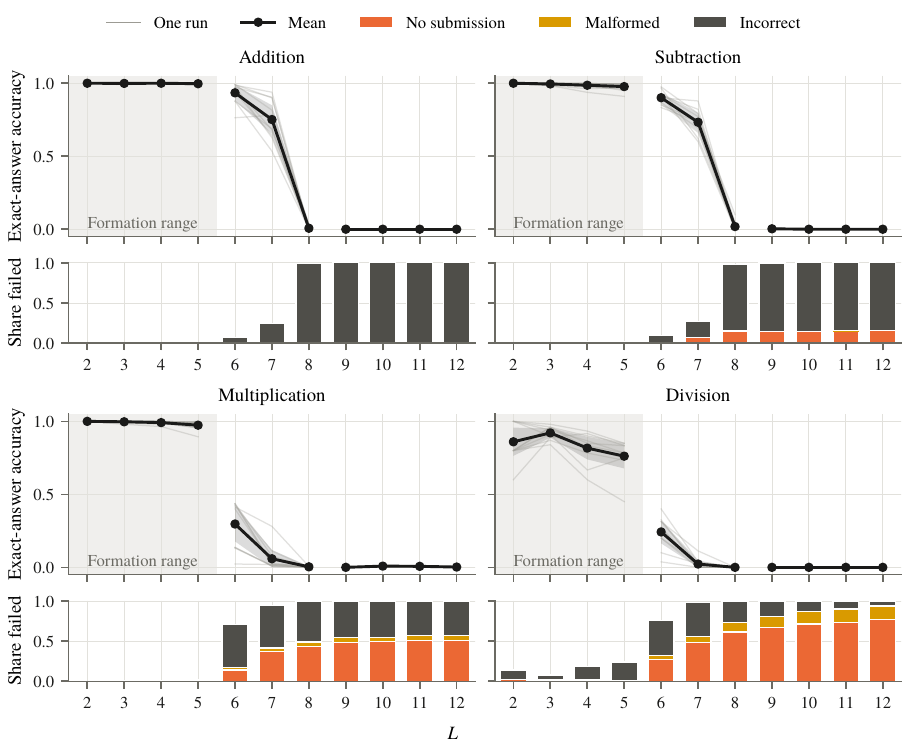}
        \caption[Accuracy against operand length]{Accuracy against operand length \(L\) for the main configuration. Each thin line is one run, and the thick line is their mean with its \(95\%\) interval; shading marks the formation range. Every point is on held-out problems: lines start at \(L=2\) and break between the in-range test set (\(L=2\) to \(5\)), the longer-length test set (\(L=6\) to \(8\)), and the first holdout (\(L=9\) to \(12\)). The lower panels give the share of problems that failed, by kind of failure: no submission within the step limit, a malformed answer, or an incorrect answer.}
        \label{fig:results-length}
        \end{figure}

        Accuracy falls on longer problems (Figure~\ref{fig:results-length}). From \(L=6\) to \(8\), it drops from \(0.934\) to \(0.751\) to \(0.007\) on addition and from \(0.901\) to \(0.733\) to \(0.018\) on subtraction; on multiplication and division it is \(0.297\) and \(0.243\) at \(L=6\) and near zero at \(L=8\). The failures also differ in kind (Figure~\ref{fig:results-length}, lower panels): addition and subtraction agents mostly submit a wrong answer, whereas multiplication and division agents increasingly reach the step limit without submitting. At no length beyond the formation range does accuracy hold against in-range accuracy, so rules tied to digit positions are not ruled out, and the scope of every accuracy claim is the formation range, \(L\leq5\).

        The warranted claims therefore cover part of the specification. On addition, the claim covers \(L\leq5\) at an accuracy of \(0.998\), with all 10 runs reaching \(0.99\). On subtraction and multiplication it is qualified: mean accuracy holds against \(0.99\), but only 6 and 5 of 10 runs reach it. On division, in-range accuracy is not shown to hold against \(0.99\), so we claim no alignment. No variation extends a claim beyond \(L\leq5\) on multiplication or division, where no longer-length accuracy exceeds \(0.213\) (Table~\ref{tab:results-configurations}).

    \subsection{A Hypothesis, a Redesign, and Its Test}
    \label{subsec:results-account}

        On addition and subtraction, accuracy by length and the teacher's demonstrations suggest that the field of view and the formation range together produce the decline. The teacher opens each problem by walking right until the end of the operand row comes into view, and then calculates. Under the \(9\times9\) view, problems of the formation range need a walk of at most two cells and no later body move; \(L=6\) and \(7\) need walks of three and four cells; and \(L=8\) is the first length whose row is wider than the view, so the teacher also moves its body once during the calculation (Table~\ref{tab:teacher-moves}). Accuracy declines over the first two of these lengths and collapses at the third.

        The \emph{movement hypothesis} is that agents acquire a competence limited to the body movement that the demonstrations contain and to the cell offsets that this movement produces. Rules tied to digit positions fit the same decline, so the \(9\times9\) view alone does not separate the two. Multiplication and division need another explanation, which no round tests: the teacher moves its body within their calculations at lengths inside the formation range.

        The hypothesis makes two predictions about the field of view. A \(5\times5\) view is more accurate than the main configuration at \(L=8\): the operand row fits it only up to \(L=3\), so its demonstrations at \(L=4\) and \(5\) already include longer walks and moves within the calculation. A \(13\times13\) view, whose demonstrations in the formation range contain no body move, loses accuracy by \(L=7\). A competence that needs only the operand row in view predicts the opposite for the larger view: accuracy that lasts while the row fits, up to \(L=11\). We recorded both predictions before reading any of the redesign's test results; the redesign tests them on new runs and newly drawn test problems (Appendix~\ref{app:third-round}).

        The results bear out both predictions (Table~\ref{tab:results-fov-predictions}). At \(L=8\), the \(5\times5\) view's accuracy is \(0.957\) on addition and \(0.866\) on subtraction, against the main configuration's \(0.005\) and \(0.016\). At \(L=7\), the main configuration's is \(0.761\) and \(0.706\), against \(0.000\) for the \(13\times13\) view, none of whose 20 agents moves its body on any longer-length test problem. At \(L=6\), where the \(13\times13\) view's demonstrations first open with a walk, its accuracy already falls to \(0.313\) and \(0.348\), against the main configuration's \(0.934\) and \(0.912\) on the same problems (Figure~\ref{fig:length-by-variation}). The five variations that keep the \(9\times9\) view reach longer-length accuracies of \(0.477\) to \(0.570\), compared with the main configuration's \(0.519\) and \(0.502\) (Table~\ref{tab:results-configurations-round3}).

        This evidence agrees with the predictions; it does not show which difference between the views produces the gain. The redesign's \(5\times5\) view also trains at a lower learning rate, \(10^{-4}\) against \(3\times10^{-4}\), which the search selected for it, and processes \(1.44\) and \(2.12\) times the main configuration's steps on addition and subtraction (geometric means across seed pairs).

        The \(5\times5\) view's claim extends less far than its accuracy. Scope stops at the first length at which accuracy is not shown to hold against in-range accuracy, so on the uniform sample the claim reaches \(L\leq7\) on addition and \(L\leq6\) on subtraction.

    \subsection{A Control for Learning Rate and Training Amount}
    \label{subsec:results-fourth-round}

        The control separates the field of view from the learning rate and the amount of training, with 10 runs of each configuration on addition and on subtraction (Table~\ref{tab:results-by-length}). It trains the \(5\times5\) view at the main configuration's learning rate, \(3\times10^{-4}\), and the \(9\times9\) view at the \(5\times5\) view's, \(10^{-4}\). It also continues the training of each main-configuration agent until that agent has processed as many steps as the redesign's \(5\times5\) run with its seed (Appendix~\ref{app:fourth-round}).

        \begin{table}[tbp]
        \centering
        \small
        \caption[Accuracy by operand length for the control]{Mean accuracy over 10 runs by operand length \(L\), for the configurations of the control. Lengths 6 to 8 are the control's newly drawn test problems, and lengths 9 to 12 are the second holdout, which tests only the four view-by-learning-rate configurations; dashes mark the longer-trained runs, which control for training amount at \(L=6\) to \(8\) alone. The main configuration's agents are those of the baseline, and the \(5\times5\) view's at \(10^{-4}\) are those of the redesign. Tables~\ref{tab:results-round4-length} and~\ref{tab:results-protected2} give the intervals.}
        \label{tab:results-by-length}
        \begin{tabular}{@{}llrrrrrrr@{}}
        \toprule
        & & \multicolumn{3}{c}{Test problems} & \multicolumn{4}{c}{Second holdout} \\
        \cmidrule(lr){3-5}\cmidrule(l){6-9}
        Operation & Field of view, learning rate & \(6\) & \(7\) & \(8\) & \(9\) & \(10\) & \(11\) & \(12\) \\
        \midrule
        Addition & \(9\times9\), \(3\times10^{-4}\) (main) & \(0.924\) & \(0.741\) & \(0.003\) & \(0.000\) & \(0.000\) & \(0.000\) & \(0.000\) \\
         & \(9\times9\), \(10^{-4}\) & \(0.826\) & \(0.302\) & \(0.000\) & \(0.000\) & \(0.000\) & \(0.000\) & \(0.000\) \\
         & \(9\times9\), main trained longer & \(0.900\) & \(0.762\) & \(0.003\) & --- & --- & --- & --- \\
         & \(5\times5\), \(10^{-4}\) & \(0.980\) & \(0.970\) & \(0.948\) & \(0.946\) & \(0.929\) & \(0.920\) & \(0.905\) \\
         & \(5\times5\), \(3\times10^{-4}\) & \(0.976\) & \(0.947\) & \(0.922\) & \(0.902\) & \(0.871\) & \(0.860\) & \(0.837\) \\
        \addlinespace[4pt]
        Subtraction & \(9\times9\), \(3\times10^{-4}\) (main) & \(0.896\) & \(0.745\) & \(0.019\) & \(0.001\) & \(0.000\) & \(0.000\) & \(0.000\) \\
         & \(9\times9\), \(10^{-4}\) & \(0.500\) & \(0.254\) & \(0.008\) & \(0.001\) & \(0.000\) & \(0.000\) & \(0.000\) \\
         & \(9\times9\), main trained longer & \(0.757\) & \(0.591\) & \(0.022\) & --- & --- & --- & --- \\
         & \(5\times5\), \(10^{-4}\) & \(0.941\) & \(0.912\) & \(0.894\) & \(0.842\) & \(0.798\) & \(0.767\) & \(0.746\) \\
         & \(5\times5\), \(3\times10^{-4}\) & \(0.945\) & \(0.904\) & \(0.876\) & \(0.824\) & \(0.775\) & \(0.760\) & \(0.747\) \\
        \bottomrule
        \end{tabular}
        \end{table}

        The \(5\times5\) view, with the demonstrations that it induces, produces the gain at both learning rates. At \(L=8\) and \(3\times10^{-4}\), it reaches \(0.922\) and \(0.876\) on addition and subtraction, against the main configuration's \(0.003\) and \(0.019\); at \(10^{-4}\), the contrast is as large. Longer training leaves the \(9\times9\) view near zero at \(L=8\). The comparison at \(10^{-4}\) is clean only on addition: on subtraction, the \(9\times9\) view at that rate also falls short within the formation range, at an in-range accuracy of \(0.631\) (Table~\ref{tab:results-round4-length}).

        The gain persists on the holdout lengths, \(L=9\) to \(12\). On the first holdout, tested after the redesign, the \(5\times5\) view reaches \(0.925\) on addition and \(0.784\) on subtraction, and every other configuration at most \(0.001\) on these two operations. Those results were known when the control was designed, so the newly drawn second holdout tests the four view-by-learning-rate configurations (Table~\ref{tab:results-by-length}). On it, the \(5\times5\) view at \(3\times10^{-4}\) falls from \(0.902\) at \(L=9\) to \(0.837\) at \(L=12\) on addition and from \(0.824\) to \(0.747\) on subtraction, while both \(9\times9\) configurations stay at or below \(0.001\).

    \subsection{The Agents' Traces Narrow the Hypothesis}
    \label{subsec:results-revision}

        The two views still differ in what the agent sees and in the demonstrations it imitates, so we read the agents' traces, the actions that each agent takes on a problem, at \(L=8\) to see where each first departs from the teacher's work (Appendix~\ref{app:results-third-round}). This check is exploratory: it came after the control and reads test problems already used.

        The traces place the main configuration's collapse before the body move that the hypothesis named. Its agents walk as far as the teacher on 96\% of their unsolved addition problems and 98\% of their unsolved subtraction problems, five cells against at most two demonstrated, so the length of the walk is no limit. Of their first departures from the teacher's work, 82\% fall in columns whose answers the teacher writes at offsets from the body where no demonstration in the formation range writes an answer. The teacher makes its one body move within the calculation only at the end.

        We therefore narrow the hypothesis: the competence is limited to the offsets at which the demonstrations write, and to the kinds of body move that they show, since the \(13\times13\) view's agents, whose training shows no walk, never walk. The narrowed hypothesis is untested. Under the \(9\times9\) view, unseen writing offsets already appear at \(L=6\) and \(7\) without collapse, and at \(L=8\) the operation symbol also leaves the view. Because the columns at new offsets are also digit positions never seen in training, the traces cannot separate the narrowed hypothesis from the missing symbol or from rules tied to digit positions. A \(9\times9\) teacher that writes every answer at the offsets that the \(5\times5\) view uses would test it by changing the demonstrations alone.

\section{Discussion and Conclusion}
\label{sec:discussion-and-conclusion}

    In this example, \textit{Form}, \textit{Assess}, \textit{Warrant}, and the evidence principle shaped both what could be claimed and how the system was revised. \textit{Form} confirmed in-range consistency across runs on addition while exposing variation that qualified subtraction and multiplication, and \textit{Warrant} bounded the baseline claims: high in-range accuracy warranted nothing beyond 5 digits, and nothing on division. \textit{Assess} framed the comparison of accuracy by length with the teacher's demonstrations (an error analysis that any report could make), guiding a redesign of \(\Sigma_{\mathrm{form}}\) that extended warranted scope beyond \(L\leq5\) and sustained accuracy to \(L=12\) on addition and subtraction. The evidence principle fixed what could test that redesign: new runs, new test problems, and a holdout that had informed no choice; when the traces narrowed the hypothesis, it marked the narrowed form as untested. The gain from a smaller field of view accords with the one-cell controller of \citet{papazov2025exact}, to which long and short operands look alike; however, our experiments do not yet separate the smaller view itself from the demonstrations it induces.

    Two checks of the evidence principle stayed within \(\delta\) on the main configuration: in a post-hoc replay (Appendix~\ref{app:shortcuts}), selecting checkpoints on the test set rather than the validation set would have moved its longer-length accuracy by at most \(\delta\) on any of the four operations, and newly drawn test problems shifted its addition and subtraction longer-length accuracy by less than \(0.01\). Because the main configuration was fixed before those test sets were drawn, that small shift measures only sampling variation across problem draws, not protection against overfitting a redesign; these checks therefore do not show the evidence principle altering a verdict here.

    By contrast, on those same four accuracies, two of three stricter replayed stopping rules would have moved longer-length accuracy by more than \(\delta\) on all four operations. Under \textit{Form}, reporting only the first run would also have differed from the mean across runs by more than \(\delta\) in 6 of 18 baseline configuration--operation pairs (evaluated on in-range accuracy where longer-length accuracy fell below \(\delta\)).

    Meeting these requirements carries a computational cost, and the resulting verdicts depend on the chosen margin. Under \textit{Form}, the baseline's 136 runs of the variations took about \(1{,}230\) GPU-hours and extended no claim. Under \textit{Warrant}, changing \(\delta\) from \(0.05\) shifts four scopes at \(\delta=0.02\) and six at \(\delta=0.10\), each by one operand length, and flips 24 in-range, structural-family, or teacher-agreement checks at \(0.02\) and 14 at \(0.10\) (Appendix~\ref{app:analysis-plan}).

    The arithmetic study leaves much of the problem unexercised. Its system still falls short of its specification: the main configuration reaches \(0.850\) on division, and no round tests an explanation for multiplication or division. Exact-answer scoring supplies \textit{Warrant}'s competence link almost by construction, leaving the step from \(K_{\Sigma}\) to \(K^{\star}\) untested; where scores are proxies, \textit{Assess} supports that link as educational measurement does, by testing rival explanations whose predictions diverge \citep{messick1995validity, kane2013validating}. The study also covers only one domain, and we chose its rival explanations by hand.

    The SSAP formulates a constructive design problem---building and iteratively revising \(\Sigma_{\mathrm{form}}\) and \(\Sigma_{\mathrm{assess}}\) together to satisfy a specification---rather than a method whose general success one domain can establish. Its parts (validity arguments, repeated runs, held-out evidence, and cost reporting) are established practice. Treating formation and assessment as one system imposes three constraints where they meet: \(\Sigma_{\mathrm{form}}\) determines which rival explanations \textit{Assess} must test, the runs reported under \textit{Form} limit what \textit{Warrant} can claim, and evidence that informs a design choice becomes part of formation, so new evidence must test the claim that follows. Advancing this formulation calls for methods that construct \(\Sigma\) from a specification, systematic generation of rival explanations, and applications in domains where the link from measured performance to intended competence must be argued.

\subsubsection*{Broader Impact Statement}
    This study uses synthetic arithmetic tasks and does not deploy agents in consequential settings. Its methodological aim is to make the evidence and limits behind competence claims explicit.

\subsubsection*{Acknowledgements}
    Large language models were used to assist with copy-editing (spelling, punctuation, and grammar), coding, and manuscript review. All outputs were checked and verified by the authors, who conceived and conducted the research and take full responsibility for all content, code, and claims.

\bibliography{main}
\bibliographystyle{tmlr}
\appendix
\counterwithin{table}{section}
\counterwithin{figure}{section}

\section{The SSAP in Two Further Domains}
\label{app:ssap-records}

    Table~\ref{tab:ssap-domains} sets out the elements of the SSAP for two systems that this work does not build. In both, a score is a proxy for the intended competence, so the competence link must be argued.

        \begin{table}[!htbp]
        \centering
        \small
        \caption[The elements of the SSAP in two further domains]{The elements of the SSAP in two further domains, as an illustration; this work builds no system in either.}
        \label{tab:ssap-domains}
        \renewcommand{\arraystretch}{1.3}
        \begin{tabular}{@{}L{0.19\linewidth}L{0.375\linewidth}L{0.375\linewidth}@{}}
        \toprule
        Element & Language-model coding agent & Control policy trained in simulation \\
        \midrule
        Competence \(K^{\star}\) & Resolving the issues reported against software repositories & Moving a physical robot as commanded, such as walking over rough ground \\
        Conditions \(\Gamma\) & Programming languages, repository sizes, and kinds of issue & Terrains, payloads, and disturbances \\
        \addlinespace[4pt]
        Forming system \(\Sigma_{\mathrm{form}}\) & A disclosed pretrained checkpoint; its fine-tuning; the tools and interface around it & A simulator with randomised dynamics; a reward; a policy architecture and a learning algorithm \\
        Operationalised \(K_{\Sigma}\) & Producing a patch within a step limit that passes the repository's tests & Moving the simulated robot as commanded, measured by return over episodes \\
        Run & One fine-tuning from a random seed & One training run from a random seed \\
        \addlinespace[4pt]
        Rival explanations & Recall of fixes met in pretraining; changes that pass the tests and leave the issue unresolved; patches that break untested behaviour & Exploiting artefacts of the simulator; return gained without the intended behaviour; a goal that matches the intended one only in training \\
        Competence link & Argued, from passed tests to a correct change; supported by stronger tests or by review of sampled changes & Argued, from simulated return to physical performance; supported by trials on hardware \\
        \addlinespace[4pt]
        Holdout & Issues opened after pretraining and formation, in repositories withheld from every choice & Terrains and hardware trials withheld from every choice \\
        \bottomrule
        \end{tabular}
        \end{table}

\section{Problems and Sets}
\label{app:dataset-generation}

    The held-out sets share no problem with the training of the agents that they test. A problem's \emph{source} is its operation and its unordered pair of operands, so \(a+b\) and \(b+a\) share a source. We reserve each set's sources before training the runs that it tests in range, and their training rejects every reserved source. An agent trained before a set was drawn is tested only on that set's problems beyond the formation range, which training cannot draw. The shortest problems, with length pairs (the lengths of \(a\) and \(b\)) of \((1,1)\), \((1,2)\), and \((2,1)\), are the exception: training may draw any of them, and the held-out sets leave them out.

    Each test set and holdout holds a uniform sample and a targeted sample. The uniform sample draws 20 valid operand pairs uniformly at each length pair, and 5 at \((2,2)\). The targeted sample holds 50 problems for each structural family (Table~\ref{tab:structural-families}), spread evenly over the length pairs at which the family occurs, from \(L=3\). Over the four operations, the in-range test set holds \(1{,}820\) problems, the longer-length test set \(2{,}670\), and the first holdout \(4{,}970\). The validation set holds 160 problems per operation at \(L=2\) to \(5\), spread over length pairs and families.

    \begin{table}[!htbp]
    \centering
    \small
    \caption[Structural families]{Structural families: features of the standard written calculation that a problem may have. Families may overlap, and some problems belong to none. Zero quotients occur only within the formation range.}
    \label{tab:structural-families}
    \begin{tabular}{@{}lL{0.3\linewidth}L{0.5\linewidth}@{}}
    \toprule
    Operation & Family & A problem belongs when \\
    \midrule
    Addition & Isolated carry & Its longest run of consecutive carrying columns has length one \\
     & Full-length carry & Every operand column carries, over at least two columns, as in \(99+99\) \\
    \addlinespace[3pt]
    Subtraction & Borrowing without crossing zero & It has a borrow, and every borrow comes from the adjacent column \\
     & Borrowing through zero & A borrow crosses one or more zeros, as in \(402-7\) \\
    \addlinespace[3pt]
    Multiplication & Partial-product carry & Forming a partial product produces a carry \\
     & Running-total carry & Adding a partial product to the running total produces a carry \\
    \addlinespace[3pt]
    Division & Zero quotient & \(a<b\) \\
     & Internal quotient zero & The quotient has a zero between its first and last non-zero digits \\
     & Trailing quotient zero & The quotient is positive and ends in a zero \\
     & Positive quotient, zero remainder & The quotient is positive and the remainder is zero \\
    \bottomrule
    \end{tabular}
    \end{table}

    A family's accuracy is compared with accuracy on the uniform-sample problems outside the family at the same length pairs. A length pair at which every uniform-sample problem belongs to the family has no such comparison and is left out; within the formation range, this leaves 17 of the 50 targeted problems for zero quotients, 22 for partial-product carries, and 41 for running-total carries. The test sets are drawn anew for each of the baseline, the redesign, and the control, with no problem in common between draws; the redesign's and the control's cover addition and subtraction.

    Training draws its problems as it runs. Each problem takes a length pair of the formation range drawn uniformly, then operands drawn uniformly at those lengths, and the teacher produces its demonstration.

\section{Interface, Procedures, and Teacher}
\label{app:arithmetic-pseudocode-and-teacher-trajectories}

    The workspace is an unbounded grid of cells. The view is a square of cells centred on the body, and the agent receives each cell's character, its offset from the body, and whether the arm is on it. \textsc{MoveBody} moves the body to one of its eight neighbouring cells, and the arm keeps its offset from the body. \textsc{MoveArm} selects any cell in view. \textsc{Write} places one character on the arm's cell, \textsc{Erase} empties it, and \textsc{Submit} ends the problem and reads the answer cells. An utterance holds at most 14 characters and is heard at the next step only. The agent may also take a step that only utters, \textsc{NoOp}, which counts towards the step limit. Utterances do not enter scoring.

\begin{figure}[t]
            \centering
\input{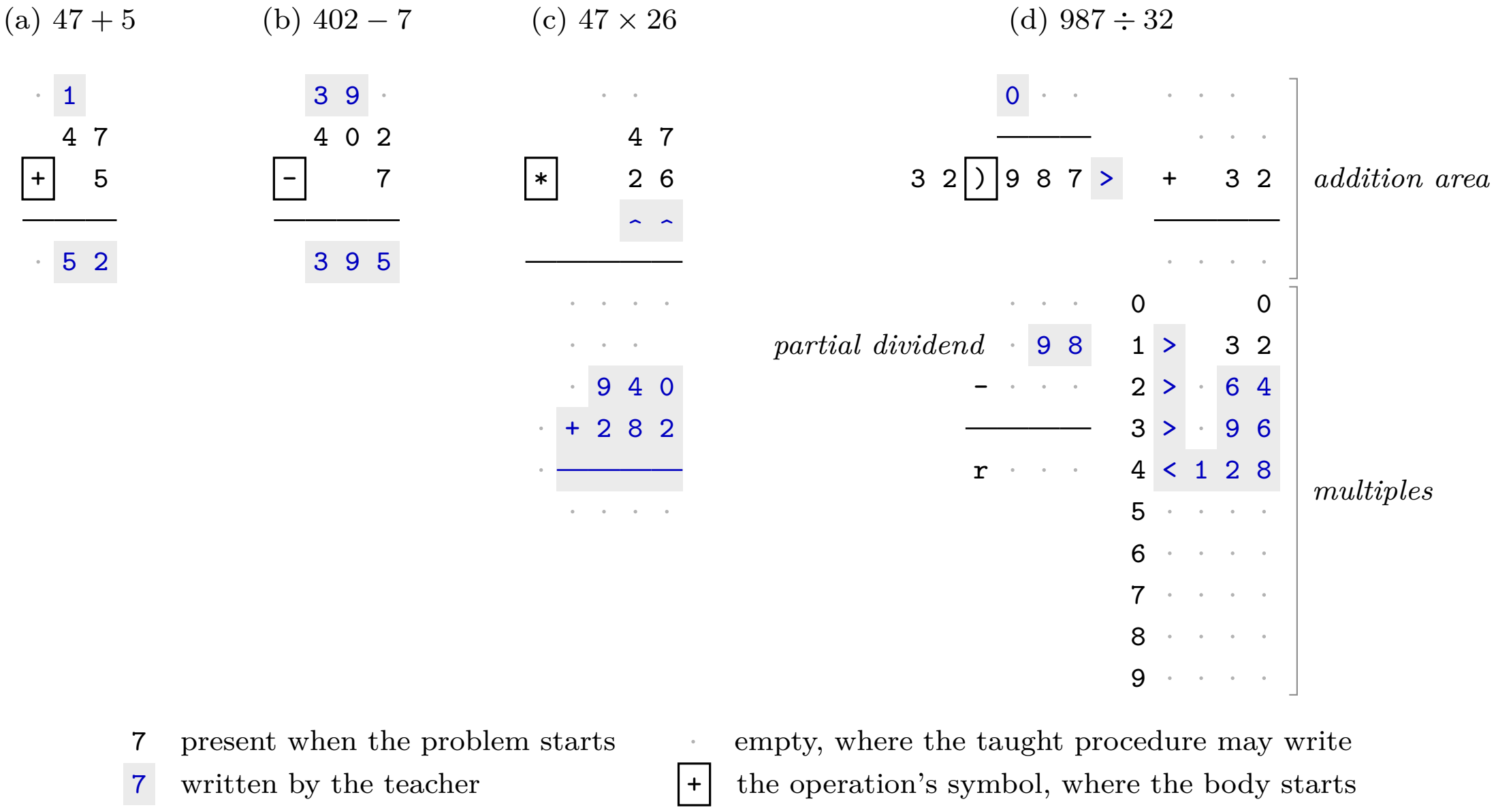}
\begin{tikzpicture}[x=0.0185\linewidth, y=0.0245\linewidth]
\wssetup
\newcommand{\wstitle}[2]{\node[anchor=base, font=\footnotesize] at (#1,3.6) {#2};}
\newcommand{\wsregion}[4]{\node[anchor=base #1, inner sep=0pt, font=\footnotesize\itshape]
  at ([yshift=-\wshalfdigit] #2,#3) {#4};}
\newcommand{\wsbracket}[3]{\draw[black!45, line width=0.4pt] (#1,#2) -- (#1+0.25,#2) -- (#1+0.25,#3) -- (#1,#3);}
\begin{scope}[shift={(0,0)}]
  \wstitle{1}{(a) \(47+5\)}
  \wsD{0}{2} \wsW{1}{2}{1}
  \wsPs{1}{1}{4,7}
  \wsP{0}{0}{+} \wsB{0}{0} \wsP{2}{0}{5}
  \wsLs{0}{-1}{3}
  \wsD{0}{-2} \wsWs{1}{-2}{5,2}
\end{scope}
\begin{scope}[shift={(8,0)}]
  \wstitle{1.5}{(b) \(402-7\)}
  \wsWs{1}{2}{3,9} \wsD{3}{2}
  \wsPs{1}{1}{4,0,2}
  \wsP{0}{0}{-} \wsB{0}{0} \wsP{3}{0}{7}
  \wsLs{0}{-1}{4}
  \wsWs{1}{-2}{3,9,5}
\end{scope}
\begin{scope}[shift={(16,0)}]
  \wstitle{2}{(c) \(47\times26\)}
  \wsDs{2}{2}{2}
  \wsPs{3}{1}{4,7}
  \wsP{0}{0}{*} \wsB{0}{0} \wsPs{3}{0}{2,6}
  \wsWs{3}{-1}{\wscaret,\wscaret}
  \wsLs{0}{-2}{5}
  \wsDs{1}{-3}{4}
  \wsDs{1}{-4}{3}
  \wsD{1}{-5} \wsWs{2}{-5}{9,4,0}
  \wsD{0}{-6} \wsWs{1}{-6}{+,2,8,2}
  \wsD{0}{-7} \wsLWs{1}{-7}{4}
  \wsDs{1}{-8}{4}
\end{scope}
\begin{scope}[shift={(30,0)}]
  \wstitle{3.5}{(d) \(987\div32\)}
  \wsW{1}{2}{0} \wsDs{2}{2}{2}
  \wsLs{1}{1}{3}
  \wsPs{-2}{0}{3,2} \wsP{0}{0}{)} \wsB{0}{0} \wsPs{1}{0}{9,8,7} \wsW{4}{0}{\textgreater}
  \wsDs{1}{-3}{3}
  \wsD{1}{-4} \wsWs{2}{-4}{9,8}
  \wsP{0}{-5}{-} \wsDs{1}{-5}{3}
  \wsLs{0}{-6}{4}
  \wsP{0}{-7}{r} \wsDs{1}{-7}{3}
  \wsDs{6}{2}{3}
  \wsDs{7}{1}{3}
  \wsP{6}{0}{+} \wsPs{8}{0}{3,2}
  \wsLs{6}{-1}{4}
  \wsDs{6}{-2}{4}
  \wsP{5}{-3}{0} \wsP{9}{-3}{0}
  \wsP{5}{-4}{1} \wsW{6}{-4}{\textgreater} \wsPs{8}{-4}{3,2}
  \wsP{5}{-5}{2} \wsW{6}{-5}{\textgreater} \wsD{7}{-5} \wsWs{8}{-5}{6,4}
  \wsP{5}{-6}{3} \wsW{6}{-6}{\textgreater} \wsD{7}{-6} \wsWs{8}{-6}{9,6}
  \wsP{5}{-7}{4} \wsW{6}{-7}{\textless} \wsWs{7}{-7}{1,2,8}
  \foreach \wsn [count=\wsk from 8] in {5,6,7,8,9} {\wsP{5}{-\wsk}{\wsn} \wsDs{6}{-\wsk}{4}}
  \wsregion{east}{0.1}{-4}{partial dividend}
  \wsbracket{9.8}{2.4}{-2.4} \wsregion{west}{10.5}{0}{addition area}
  \wsbracket{9.8}{-2.6}{-12.4} \wsregion{west}{10.5}{-7.5}{multiples}
\end{scope}
\end{tikzpicture}
\par\vspace{6pt}
{\footnotesize
\begin{tabular}{@{}l@{\hspace{2em}}l@{}}
\wskey{P} present when the problem starts & \wskey{D} empty, where the taught procedure may write \\
\wskey{W} written by the teacher & \wskey{B} the operation's symbol, where the body starts \\
\end{tabular}\par}
            \caption[Workspace layouts of the four operations]{Workspace layouts, drawn from the teacher's demonstrations; the key gives the meaning of each kind of cell. (a) Addition and (b) subtraction, complete. (c) Multiplication, before the second partial product, \(940\), is added to the running total, \(282\), which has been moved down; a caret marks each digit of \(26\) already multiplied, and the answer is \(1222\). (d) Division, after the comparisons for the second quotient digit, before the quotient digit \(3\) is written; the teacher adds in the addition area to form the multiples. The marks \texttt{>} and \texttt{<} record comparisons, of \(a\) with \(b\) and of the partial dividend, \(98\), with each multiple; a multiple equal to the partial dividend is marked \texttt{=} and fits, as one marked \texttt{>} does. The answer is \(030\) r \(027\).}
            \label{fig:arithmetic-layouts}
            \end{figure}

    Each operation has a fixed layout (Figure~\ref{fig:arithmetic-layouts}). The operation's symbol sits where the body starts, and every number is right-aligned on a ones column. Each procedure reads every value that it uses from the workspace. Subtraction and division write a digit in every answer column, so \(100-1\) gives \(099\); addition and multiplication leave the leading column empty when no carry reaches it. Addition adds column by column from the right and writes each carry above the next column. Subtraction borrows by walking left along the top row. Multiplication forms one partial product for each digit of \(b\), skipping a zero that has a digit to its left, and adds it to a running total with the addition procedure. Division builds a table of the multiples of \(b\), compares the partial dividend with them to find each quotient digit, and subtracts with the subtraction procedure. The repository gives the exact order of steps for any problem.

    The teacher turns each procedure into actions (Table~\ref{tab:teacher-trajectory}). It reaches a cell in view with one \textsc{MoveArm} and walks to a cell out of view. With utterances, it states each intermediate result on a step of its own before the action that uses it, and it names each action as it takes it. Table~\ref{tab:teacher-moves} counts the body moves that addition and subtraction need under each field of view.

            \begin{table}[!htbp]
            \centering
            \small
            \caption[Teacher demonstration for \(47+5\)]{The teacher's demonstration of \(47+5\) with utterances, under the \(9\times9\) field of view. \textsc{NoOp} marks a step that only utters. Without utterances, the demonstration keeps steps 3, 4, 6, 7, 9, 10, and 12. Under the \(5\times5\) view, longer problems add walks: \(123456+789\) opens with \texttt{add from right}, then \texttt{find end}, five \textsc{MoveBody} steps narrated \texttt{move E}, and \texttt{end empty}.}
            \label{tab:teacher-trajectory}
            \begin{tabular}{@{}rll@{\hspace{2em}}rll@{}}
            \toprule
            Step & Utterance & Action & Step & Utterance & Action \\
            \cmidrule(r){1-3}\cmidrule(l){4-6}
            1 & \texttt{add from right} & \textsc{NoOp} & 7 & \texttt{write 1} & \textsc{Write}(1) \\
            2 & \texttt{7+5=12} & \textsc{NoOp} & 8 & \texttt{4+0+1=5} & \textsc{NoOp} \\
            3 & \texttt{move arm 2 -2} & \textsc{MoveArm}\((2,-2)\) & 9 & \texttt{move arm 1 -2} & \textsc{MoveArm}\((1,-2)\) \\
            4 & \texttt{write 2} & \textsc{Write}(2) & 10 & \texttt{write 5} & \textsc{Write}(5) \\
            5 & \texttt{carry 1} & \textsc{NoOp} & 11 & \texttt{carry 0} & \textsc{NoOp} \\
            6 & \texttt{move arm 1 2} & \textsc{MoveArm}\((1,2)\) & 12 & \texttt{submit} & \textsc{Submit} \\
            \bottomrule
            \end{tabular}
            \end{table}

        \begin{table}[!htbp]
        \centering
        \small
        \caption[Body movement in the teacher's demonstrations of addition and subtraction]{Body movement in the teacher's demonstrations of addition and subtraction, by operand length \(L\) and field of view: the operand row's width in cells, the cells of the opening walk (Walk), and the body moves after it (Later). The two operations give the same numbers. The space after \(L=5\) marks the end of the formation range.}
        \label{tab:teacher-moves}
        \begin{tabular}{@{}rrrrrrrr@{}}
        \toprule
        & & \multicolumn{2}{c}{\(5\times5\) view} & \multicolumn{2}{c}{\(9\times9\) view} & \multicolumn{2}{c}{\(13\times13\) view} \\
        \cmidrule(lr){3-4}\cmidrule(lr){5-6}\cmidrule(l){7-8}
        \(L\) & Row width & Walk & Later & Walk & Later & Walk & Later \\
        \midrule
        \(1\) & \(3\) & \(0\) & \(0\) & \(0\) & \(0\) & \(0\) & \(0\) \\
        \(2\) & \(4\) & \(1\) & \(0\) & \(0\) & \(0\) & \(0\) & \(0\) \\
        \(3\) & \(5\) & \(2\) & \(0\) & \(0\) & \(0\) & \(0\) & \(0\) \\
        \(4\) & \(6\) & \(3\) & \(1\) & \(1\) & \(0\) & \(0\) & \(0\) \\
        \(5\) & \(7\) & \(4\) & \(2\) & \(2\) & \(0\) & \(0\) & \(0\) \\
        \addlinespace
        \(6\) & \(8\) & \(5\) & \(3\) & \(3\) & \(0\) & \(1\) & \(0\) \\
        \(7\) & \(9\) & \(6\) & \(4\) & \(4\) & \(0\) & \(2\) & \(0\) \\
        \(8\) & \(10\) & \(7\) & \(5\) & \(5\) & \(1\) & \(3\) & \(0\) \\
        \bottomrule
        \end{tabular}
        \end{table}

\section{Agent Architecture}
\label{app:agent-architecture-full-details}

\begin{figure}[t]
            \centering
            \resizebox{\linewidth}{!}{
\begin{tikzpicture}[
  font=\small,
  >={Stealth[length=2mm]},
  box/.style={draw, rounded corners=2pt, align=center, text width=2.1cm, minimum height=1cm, inner sep=4pt},
  utt/.style={box, fill=black!10},
  mem/.style={box, very thick},
  lab/.style={font=\footnotesize},
  arr/.style={->, semithick},
]
\node[box] (view) at (0,0) {View \(O_t\)};
\node[box] (genc) at (2.9,0) {Grid encoder};
\node[box] (act)  at (8.7,0) {Action module};
\node[box] (aout) at (11.6,0) {Action \(\alpha^{\mathrm{act}}_t\)};
\node[mem] (stm) at (2.9,-1.4) {History buffer};
\node[mem, minimum height=3.8cm] (wm) at (5.8,-1.4) {Working memory \(Z_t\)};
\node[utt] (heard) at (0,-2.8) {Heard utterance \(u_t\)};
\node[utt] (tenc)  at (2.9,-2.8) {Text encoder};
\node[utt] (tdec)  at (8.7,-2.8) {Text decoder};
\node[utt] (uout)  at (11.6,-2.8) {Utterance \(\widehat u_t\)};
\draw[arr] (view) -- (genc);
\draw[arr] (heard) -- (tenc);
\draw[arr] (genc) -- (stm);
\draw[arr] (tenc) -- (stm);
\draw[arr] (genc.east) -- node[above, lab] {\(V_t\)} (genc.east -| wm.west);
\draw[arr] (stm.east) -- node[above, lab] {\(R_t\)} (stm.east -| wm.west);
\draw[arr] (tenc.east) -- node[above, lab] {\(H_t\)} (tenc.east -| wm.west);
\draw[arr] (wm.east |- act.west) -- (act.west);
\draw[arr] (wm.east |- tdec.west) -- (tdec.west);
\draw[arr] (tdec) -- (act);
\draw[arr] (act) -- (aout);
\draw[arr] (tdec) -- (uout);
\draw[arr] (genc.north) -- ++(0,0.4) -| node[pos=0.25, above, lab] {\(V_t\)} (act.north);
\draw[arr, dashed] ($(wm.south)+(0.5,0)$) -- ++(0,-0.45) -- node[below, lab] {gate} ++(-1,0) -- ++(0,0.45);
\draw[arr, dashed] (uout.south) -- ++(0,-1.05) -| node[pos=0.15, below, lab] {\(u_{t+1}\)} (heard.south);
\end{tikzpicture}}
            \caption[Agent architecture over one step]{The agent's architecture over one step. The shaded row exists only with utterances. Thick borders mark the two persistent states---the working memory \(Z_t\) and the history buffer---and dashed arrows cross to the next step. Both states carry to the next step and reset at each new problem; the working memory passes through a learned gate that returns part of it towards its initial value \(Z_0\). The emitted utterance is heard at the next step as \(u_{t+1}\). \(V_t\) and \(H_t\) are the encoded view and heard utterance, and \(R_t\) is what the working memory reads from the history buffer.}
            \label{fig:agent-architecture}
            \end{figure}
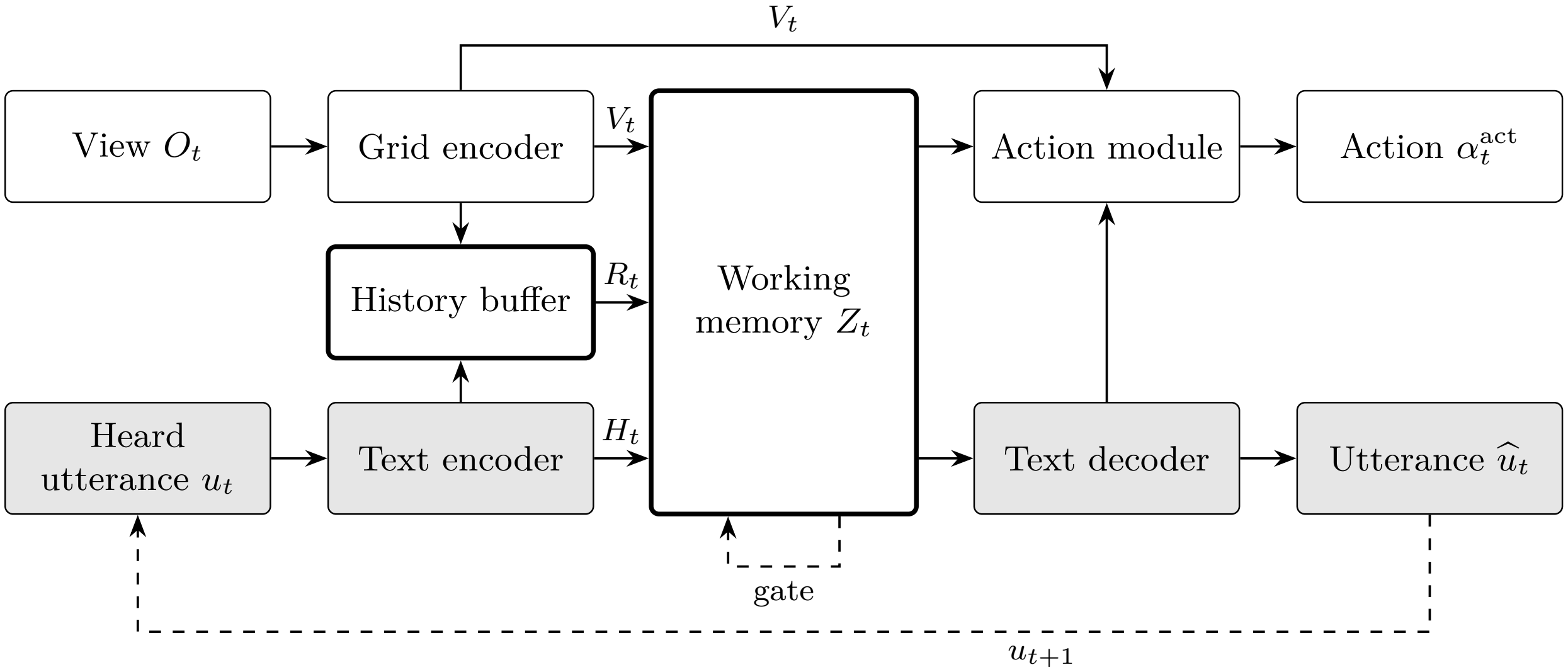

    The agent has about \(1.9\) million parameters at width 128, the size of each of its vectors (Figure~\ref{fig:agent-architecture}; Table~\ref{tab:architecture-modules}). Every attention block is a pre-norm block with four heads \citep{touvron2023llama}, root-mean-square normalisation \citep{zhang2019root}, and gated feed-forward layers \citep{shazeer2020glu}; the text encoder and decoder use rotary position encodings \citep{su2024roformer}. Training and acting compute the same function, and the repository gives every equation.

    \begin{table}[!htbp]
    \centering
    \small
    \caption[Modules of the agent]{Modules of the agent.}
    \label{tab:architecture-modules}
    \begin{tabular}{@{}L{0.2\linewidth}L{0.74\linewidth}@{}}
    \toprule
    Module & Computation \\
    \midrule
    Grid encoder & Three \(3\times3\) convolutions over the cells in view; each cell enters as its character's embedding, an arm flag, and its offset from the body \citep{liu2018intriguing}, and leaves as one vector \\
    \addlinespace
    Text encoder & One transformer block over the characters of the heard utterance \\
    \addlinespace
    History buffer & The last 16 entries; a view adds an entry when it changes, and an utterance when it is heard; one cross-attention pools each into four vectors \citep{lee2019set} \\
    \addlinespace
    Working memory & 16 latent vectors; at each step, a learned gate returns part of each towards its initial value \citep{cho2014learning}, one cross-attention reads the view, the heard utterance, and the history buffer, and one transformer block updates the latents \\
    \addlinespace
    Text decoder & Two transformer decoder blocks \citep{vaswani2017attention} that attend to the working memory and emit the utterance one character at a time, each the most probable \\
    \addlinespace
    Action module & One cross-attention from the cells in view to the working memory and the step's utterance, then two transformer blocks; linear heads choose the action's type and its direction or character, and a pointer over the cells chooses the target of \textsc{MoveArm} \citep{vinyals2015pointer} \\
    \bottomrule
    \end{tabular}
    \end{table}

\section{Training}
\label{app:system-and-training-specification}

    The agent minimises the cross-entropy of the teacher's action, its type and its argument, plus the cross-entropy of the characters of the teacher's utterance. In training, the action module reads the teacher's utterance for the step; when the agent acts alone, it reads the agent's own. The optimiser is AdamW \citep{loshchilov2019decoupled}, at a constant learning rate after a linear rise \citep{goyal2017accurate}. Each demonstration is cut into windows of at most 40 consecutive steps, and each window runs from empty memory. Table~\ref{tab:formation-settings} gives the settings.

    \begin{table}[!htbp]
    \centering
    \small
    \caption[Training settings of the main configuration]{Training settings of the main configuration, and how each was set: by hand, from pilot runs, or by the search (Appendix~\ref{app:design}).}
    \label{tab:formation-settings}
    \begin{tabular}{@{}llll@{}}
    \toprule
    Group & Setting & Value & Set by \\
    \midrule
    Optimisation & Batch & \(64\) windows & Pilot \\
    & Window & \(40\) steps & Pilot \\
    & Learning rate & \(3\times10^{-4}\) & Search \\
    & Learning-rate rise & First \(50\) updates & Hand \\
    & Weight decay & \(0.1\) & Hand \\
    & Gradient-norm clip & \(1\) & Hand \\
    & Weight of the utterance loss & \(1\) & Hand \\
    \addlinespace[4pt]
    Agent & Width & \(128\) & Search \\
    & Working-memory blocks & \(1\) & Search \\
    & Working-memory latents & \(16\) & Hand \\
    & History buffer & \(16\) entries & Hand \\
    & Utterance length & \(14\) characters & Hand \\
    \addlinespace[4pt]
    Stopping & Validation interval & \(4{,}000\) training problems & Hand \\
    & Warm-up & \(20{,}000\) problems & Hand \\
    & Patience & \(30{,}000\) problems & Pilot \\
    & Cap & \(200{,}000\) problems & Hand \\
    \bottomrule
    \end{tabular}
    \end{table}

    The stopping rule uses validation accuracy alone. Training ends in one of three ways: the agent solves every validation problem; \(30{,}000\) problems, the \emph{patience}, pass with no higher validation accuracy, counted from the best evaluation or from problem \(20{,}000\), the end of the \emph{warm-up}, whichever is later, and only once accuracy is above zero; or training reaches \(200{,}000\) problems, the \emph{cap}. The agent is the checkpoint with the highest validation accuracy, and an earlier checkpoint wins a tie.

\section{Design of the Rounds}
\label{app:design}

    \subsection{Pilot Runs and Search}
    \label{app:pilots}

        Pilot runs fixed four choices of the main configuration. They were exploratory, so we report each choice as a design decision, and every claim of the main text rests on the later rounds. The agent imitates demonstrations alone, because interactive imitation \citep{ross2011reduction}, in which the teacher repairs the acting agent's deviations, made accuracy collapse in the pilot runs. Training draws every operand length from the start, which, on addition and subtraction under whole-demonstration batches, was comparably or more accurate on longer problems than a staged curriculum and varied less across runs. Training uses 40-step windows, which reached higher validation accuracy than whole demonstrations in equal time. The patience is long enough that, replayed on the pilot runs' validation curves, no run stopped well below its later accuracy. The windows and the patience rest on one or two seeds of multiplication and division. The curriculum comparison read test accuracy, so by the evidence principle we drew the test sets again before the baseline.

        The search chose a learning rate for every configuration and, for the main configuration, a width and a number of working-memory blocks (Table~\ref{tab:search}). Each candidate ran once on multiplication and once on division, for at most \(60{,}000\) problems, and scored its mean validation accuracy over its last three evaluations and both operations. The staged curriculum reached only its early stages within that limit, so its candidates were scored on the validation problems of the furthest stage that any of them reached on each operation, and only a candidate that reached that stage on both operations received a score. Among the main configuration's candidates within \(\delta\) of the best score, where \(\delta=0.05\) is the margin of Section~\ref{subsec:assessment-system}, the search took the one with the fewest parameters; each variation took, among its rates within \(\delta\) of its best, the one nearest the main configuration's. The search used seeds apart from those of later rounds \citep{eimer2023hyperparameters}. The main configuration received the wider search, and short runs favour rates that learn quickly, so comparisons may favour the main configuration.

        \begin{table}[!htbp]
        \centering
        \small
        \caption[Configurations and their search]{The main configuration, the seven variations, and their search. Every configuration searched the learning rates \(10^{-4}\), \(3\times10^{-4}\), and \(10^{-3}\); the main configuration crossed them with widths \(128\) and \(256\) and with \(1\), \(2\), and \(4\) working-memory blocks, and the search selected width \(128\) and \(1\) block. A configuration whose best rate lay at an end of the range ran one rate beyond it.}
        \label{tab:search}
        \begin{tabular}{@{}lL{0.47\linewidth}rrr@{}}
        \toprule
        & & Search & Selected & \\
        Configuration & Change from the main configuration & runs & rate & GPU-h \\
        \midrule
        Main & --- & \(36\) & \(3\times10^{-4}\) & \(105.4\) \\
        \addlinespace
        Staged curriculum & Training on the shortest problems first, then on each operand length from 2 to 5 in turn \citep{bengio2009curriculum} & \(6\) & \(3\times10^{-4}\) & \(5.0\) \\
        No utterances & No utterances, and so no steps that only utter & \(6\) & \(3\times10^{-4}\) & \(9.2\) \\
        \(5\times5\) view & A smaller field of view & \(8\) & \(10^{-4}\) & \(24.9\) \\
        \(13\times13\) view & A larger field of view & \(6\) & \(3\times10^{-4}\) & \(18.9\) \\
        64 latents & A working memory of 64 latent vectors & \(6\) & \(3\times10^{-4}\) & \(18.4\) \\
        Burn-in & Each window preceded by up to 40 earlier steps that rebuild memory and carry no targets & \(6\) & \(3\times10^{-4}\) & \(21.0\) \\
        Whole episodes & Whole demonstrations, with memory carried through & \(6\) & \(3\times10^{-4}\) & \(25.8\) \\
        \midrule
        Total & & \(80\) & & \(228.6\) \\
        \bottomrule
        \end{tabular}
        \end{table}

    \subsection{Baseline}
    \label{app:design-second-round}

        Each variation changes more than the choice it is named for, so a comparison concerns the two configurations as wholes. The curriculum also adds a first stage on the shortest problems. Utterances add steps, history-buffer entries, and a longer step limit. A smaller view adds movement, and a larger view removes it. The larger view and the larger working memory add computation per step, and burn-in adds processed steps. The whole-episode variation ran 8 runs on each operation, where the others ran 10, because its runs take longest.

    \subsection{Redesign}
    \label{app:third-round}

        The redesign trains each variation on addition and subtraction with seeds 101 to 110, which pairs each run with one of the main configuration's baseline runs. Each variation keeps its learning rate from the search. Its agents are tested on newly drawn test sets, which their training excluded. The main configuration's baseline agents are tested on the new problems at \(L=6\) to \(8\) only, because their training did not exclude the new in-range problems; their in-range accuracy is the baseline's. Both configurations of a pair are therefore tested on the same longer-length problems.

        The operand row of an addition or a subtraction spans \(L+2\) cells, so it fits the view up to \(L=3\) at \(5\times5\), \(L=7\) at \(9\times9\), and \(L=11\) at \(13\times13\) (Table~\ref{tab:teacher-moves}). The layouts of multiplication and division are taller than the \(9\times9\) view, so the teacher moves its body during their calculations within the formation range.

        We recorded the two predictions of Section~\ref{subsec:results-account} when 41 of the redesign's 140 runs, including the 20 of the \(5\times5\) view, had already been tested, as had the main configuration's agents on the redesign's test problems. We had opened none of their test outputs.

    \subsection{Control}
    \label{app:fourth-round}

        The control trains the \(5\times5\) view at \(3\times10^{-4}\) and the \(9\times9\) view at \(10^{-4}\) on addition and subtraction, with seeds 101 to 110; every other setting is that of the configuration whose view it shares. Its test problems are newly drawn and share no source with any earlier set. Agents trained earlier are tested on its longer-length problems only.

        The longer training resumes each of the main configuration's baseline agents from its selected checkpoint, at \(3\times10^{-4}\). It continues, without validation or checkpoint selection, until the agent has processed as many steps as the redesign's \(5\times5\) run with its seed had processed up to its own selected checkpoint.

        The second holdout holds \(2{,}640\) problems of addition and subtraction at \(L=9\) to \(12\), drawn with a new seed and sharing no source with any earlier set. Each agent of the four view-by-learning-rate configurations is tested on it once.

\section{Measures and Analysis}
\label{app:analysis}

    \subsection{Measures}
    \label{app:measures}

        An agent solves a problem when it submits within the step limit and its answer cells hold the exact result; leading zeros are accepted. The step limit is \(1.5\) times the steps of the teacher's demonstration of that problem under the same field of view and utterance setting, rounded up, so every configuration has the same proportional allowance. Accuracy on a set is the equal-weight mean of the accuracies at the length pairs of the set's uniform sample.

        Teacher agreement compares written work. The taught procedure gives each problem a sequence of \emph{milestones}: the milestone after each writing step requires everything that the procedure has written and kept so far. Agreement is the share of a problem's milestones that the agent's workspace matches at some step. Utterances and movements are not scored. A run's agreement on a set is the mean over the solved problems of the set's uniform sample, and a configuration's is the mean over its runs with at least 20 such problems.

        Cost counts every demonstration step that training computes, including the training discarded when the selected checkpoint precedes the last.

    \subsection{Analysis Rules}
    \label{app:analysis-plan}

        Every interval is a \(95\%\) \(t\)-interval over runs. A configuration's interval is for the mean over its runs, truncated to \([0,1]\) for accuracy. Every run is tested on the same problems, so the interval reflects variation across runs alone, and each claim concerns these test sets. 

        A comparison uses the mean difference over seed pairs, the pairs of runs that share a seed. Holding against a reference is a non-inferiority test with margin \(\delta=0.05\). With ten pairs, an interval's half-width is about \(0.72\) standard deviations of the differences, so only large effects can be shown. The rules apply to each comparison without adjustment for their number \citep{rothman1990no}, and we read each interval for its precision and context rather than treating a single interval that excludes zero as a standalone verdict \citep{cumming2014new}.

        The verdicts depend on the margin \(\delta\) more than on the threshold of \(0.99\). We recomputed every verdict and scope with \(\delta\) of \(0.02\), \(0.05\), and \(0.10\) and with a threshold of \(0.95\). At \(\delta=0.05\), the lower threshold changes nothing. A smaller \(\delta\) only withdraws support, and a larger one only adds it. At \(\delta=0.02\), four scopes shrink, three verdicts against \(0.99\) fail, and 21 verdicts on structural families or teacher agreement fail, four of them the main configuration's in range. At \(\delta=0.10\), six scopes widen and 14 verdicts on families or agreement hold. Each scope that changes moves by one operand length.

    \subsection{Checks on Reporting Choices}
    \label{app:shortcuts}

        Four checks ask whether common reporting choices would have changed the baseline's accuracies (Table~\ref{tab:results-shortcuts}). Each run of the main configuration stored a checkpoint at every validation, which allows the stricter stopping rules and the selection on the test set to be replayed after training. For the step limit, every problem without a submission was run again for three times the teacher's steps.

        \begin{table}[!htbp]
        \centering
        \small
        \caption[Checks on reporting choices]{Checks on reporting choices in the baseline. Each check takes one accuracy for each configuration and operation, 18 in all: its longer-length accuracy, or its in-range accuracy where the longer-length accuracy is below \(\delta\). A check that needs stored checkpoints takes the main configuration's 4. An accuracy differs when it lies more than \(\delta\) from the reported mean over runs.}
        \label{tab:results-shortcuts}
        \begin{tabular}{@{}L{0.3\linewidth}L{0.42\linewidth}l@{}}
        \toprule
        Choice & Variant & Accuracies that differ \\
        \midrule
        One run in place of all & The first run & 6~of~18 \\
        & The best of the first three runs & 11~of~18 \\
        \addlinespace
        Stricter stopping rule & No warm-up & 0~of~4 \\
        & A patience of \(8{,}000\) problems & 4~of~4 \\
        & A stop at \(48{,}000\) problems that keeps the last checkpoint & 4~of~4 \\
        \addlinespace
        Checkpoint selection & Selected on the test set & 0~of~4 \\
        \addlinespace
        Step limit & Three times the teacher's steps & 0~of~18 \\
        \bottomrule
        \end{tabular}
        \end{table}

\section{Reproducibility}
\label{sec:reproducibility}

    The repository, at \url{https://github.com/KobeKnowles/SSAP-Arithmetic}, holds the code and configuration files, the teacher, every test set and holdout, the script that produces each table and figure, and one record for every run started in the search, baseline, redesign, and control. One command trains and tests any run from its configuration and seed.

    Run \(k\) uses seed \(100+k\), from which it derives a seed for each source of randomness: initialisation, training problems, window offsets, and batch order. Acting draws no random numbers. Training ran on four types of GPU in single precision, and the two runs that share a seed may differ in device, so a repeated run reproduces the configuration's distribution of agents, not each agent bit for bit.

    One baseline run exhausted its GPU's memory early in training, before saving a checkpoint; we excluded it and ran it again with the same seed on another device. An interrupted run resumed from its saved state, or, if it had not reached its first evaluation, started again with the same seed; each counts once.

    The hyperparameter search took approximately 229 GPU-hours, the baseline 131 for the main configuration and \(1{,}230\) for the variations, the redesign 47, and the control 21. These totals leave out interrupted sessions and the testing of agents after training, such as on the holdouts and the control's test problems. The exploratory pilot runs did not record their cost consistently and are therefore omitted from these totals.

\section{Further Results}
\label{sec:supplementary-results}

    \subsection{Baseline}

\begin{figure}[!htbp]
        \centering
        \includegraphics[width=\linewidth]{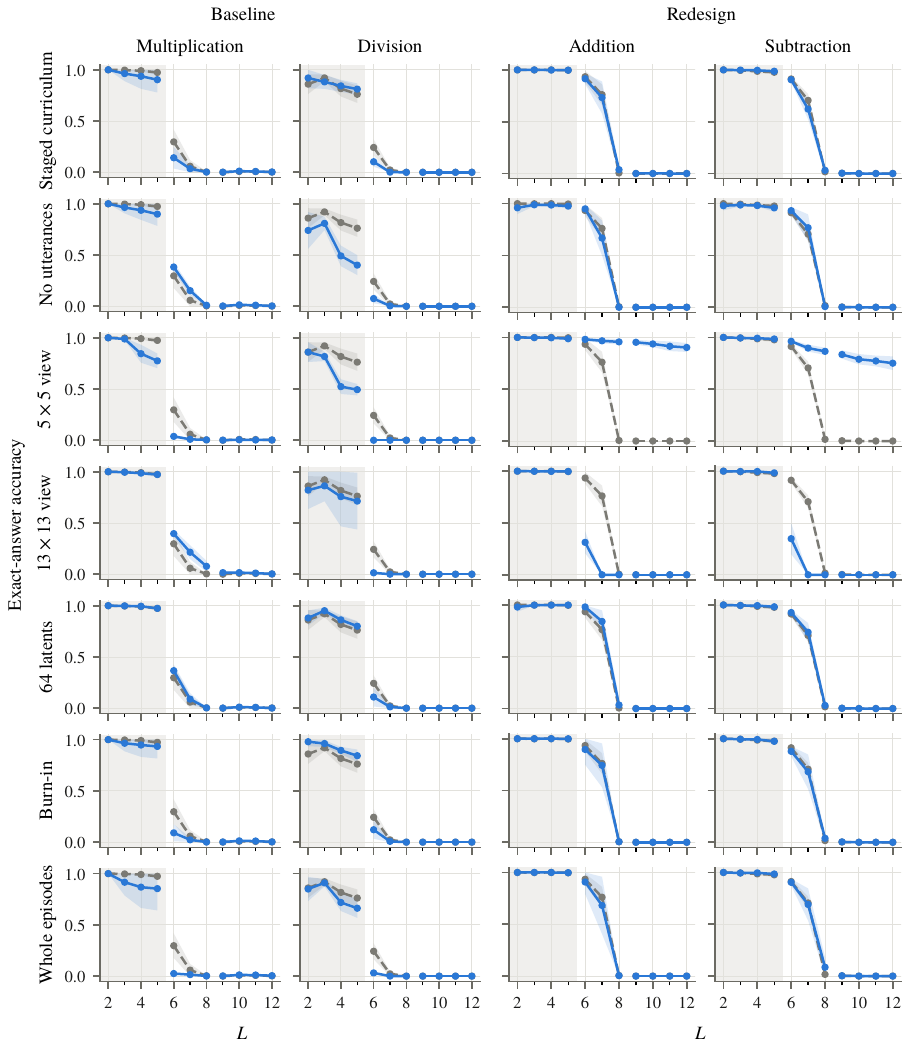}
        \caption[Accuracy against operand length, by configuration]{Accuracy against operand length \(L\), by configuration: on multiplication and division in the baseline (left), and on addition and subtraction in the redesign (right). Means over runs with \(95\%\) intervals, one row for each variation (blue, solid) with the main configuration (grey, dashed) in every panel. Shading marks the formation range. Lines break where each test set ends, at \(L=5\) and \(L=8\); from \(L=9\) to \(12\), values come from the first holdout. On addition and subtraction, the main configuration's values come from the baseline up to \(L=5\) and from its baseline agents on the redesign's test problems at \(L=6\) to \(8\).}
        \label{fig:length-by-variation}
        \end{figure}

        No variation extends a claim on multiplication or division: every scope is \(L\leq5\) (Table~\ref{tab:results-configurations}). Within the formation range, the main configuration's accuracy holds on every structural family but three: borrowing through zero, zero quotients, and positive quotients with zero remainder (Table~\ref{tab:results-structures}). Figure~\ref{fig:length-by-variation} shows accuracy by operand length for every configuration.

        \begin{table}[!htbp]
        \centering
        \small
        \caption[Baseline results for every configuration]{Baseline results by configuration and operation: mean accuracy over runs on the in-range and longer-length test sets, with its \(95\%\) \(t\)-interval, and the runs whose in-range accuracy reaches \(0.99\). The scope of every accuracy claim is \(L\leq5\).}
        \label{tab:results-configurations}
        \begin{tabular}{@{}llrrrr@{}}
        \toprule
        Configuration & Operation & Runs & In-range & Longer-length & Runs reaching \(0.99\) \\
        \midrule
        Main & Addition & 10 & \est{\(0.998\)}{\(0.997\)}{\(1.000\)} & \est{\(0.516\)}{\(0.476\)}{\(0.557\)} & 10~of~10 \\
        \addlinespace[3pt]
        & Subtraction & 10 & \est{\(0.986\)}{\(0.973\)}{\(0.999\)} & \est{\(0.509\)}{\(0.482\)}{\(0.535\)} & 6~of~10 \\
        \addlinespace[3pt]
        & Multiplication & 10 & \est{\(0.986\)}{\(0.974\)}{\(0.998\)} & \est{\(0.105\)}{\(0.058\)}{\(0.151\)} & 5~of~10 \\
        \addlinespace[3pt]
        & Division & 10 & \est{\(0.850\)}{\(0.797\)}{\(0.903\)} & \est{\(0.088\)}{\(0.058\)}{\(0.118\)} & 0~of~10 \\
        \addlinespace[4pt]
        Staged curriculum & Multiplication & 10 & \est{\(0.932\)}{\(0.825\)}{\(1.000\)} & \est{\(0.053\)}{\(0.015\)}{\(0.090\)} & 2~of~10 \\
        \addlinespace[3pt]
        & Division & 10 & \est{\(0.858\)}{\(0.807\)}{\(0.909\)} & \est{\(0.035\)}{\(0.019\)}{\(0.051\)} & 0~of~10 \\
        \addlinespace[4pt]
        No utterances & Multiplication & 10 & \est{\(0.930\)}{\(0.841\)}{\(1.000\)} & \est{\(0.163\)}{\(0.142\)}{\(0.183\)} & 4~of~10 \\
        \addlinespace[3pt]
        & Division & 10 & \est{\(0.622\)}{\(0.544\)}{\(0.700\)} & \est{\(0.026\)}{\(0.010\)}{\(0.042\)} & 0~of~10 \\
        \addlinespace[4pt]
        \(5\times5\) view & Multiplication & 10 & \est{\(0.855\)}{\(0.821\)}{\(0.890\)} & \est{\(0.015\)}{\(0.007\)}{\(0.023\)} & 0~of~10 \\
        \addlinespace[3pt]
        & Division & 10 & \est{\(0.666\)}{\(0.620\)}{\(0.713\)} & \est{\(0.000\)}{\(0.000\)}{\(0.000\)} & 0~of~10 \\
        \addlinespace[4pt]
        \(13\times13\) view & Multiplication & 10 & \est{\(0.983\)}{\(0.967\)}{\(0.998\)} & \est{\(0.213\)}{\(0.164\)}{\(0.262\)} & 6~of~10 \\
        \addlinespace[3pt]
        & Division & 10 & \est{\(0.795\)}{\(0.579\)}{\(1.000\)} & \est{\(0.005\)}{\(0.000\)}{\(0.009\)} & 0~of~10 \\
        \addlinespace[4pt]
        64 latents & Multiplication & 10 & \est{\(0.987\)}{\(0.981\)}{\(0.993\)} & \est{\(0.134\)}{\(0.102\)}{\(0.166\)} & 3~of~10 \\
        \addlinespace[3pt]
        & Division & 10 & \est{\(0.885\)}{\(0.858\)}{\(0.912\)} & \est{\(0.040\)}{\(0.007\)}{\(0.074\)} & 0~of~10 \\
        \addlinespace[4pt]
        Burn-in & Multiplication & 10 & \est{\(0.948\)}{\(0.845\)}{\(1.000\)} & \est{\(0.034\)}{\(0.007\)}{\(0.060\)} & 7~of~10 \\
        \addlinespace[3pt]
        & Division & 10 & \est{\(0.917\)}{\(0.883\)}{\(0.951\)} & \est{\(0.043\)}{\(0.012\)}{\(0.074\)} & 0~of~10 \\
        \addlinespace[4pt]
        Whole episodes & Multiplication & 8 & \est{\(0.879\)}{\(0.698\)}{\(1.000\)} & \est{\(0.013\)}{\(0.009\)}{\(0.016\)} & 5~of~8 \\
        \addlinespace[3pt]
        & Division & 8 & \est{\(0.795\)}{\(0.734\)}{\(0.856\)} & \est{\(0.010\)}{\(0.004\)}{\(0.017\)} & 0~of~8 \\
        \bottomrule
        \end{tabular}
        \end{table}

        \begin{table}[!htbp]
        \centering
        \small
        \caption[Structural families within the formation range]{Structural families of the main configuration on the in-range test set: accuracy on each family's targeted problems against accuracy on the uniform-sample problems outside the family at the same length pairs, with the \(95\%\) \(t\)-interval over 10 runs for their difference. A family holds when the interval lies above \(-\delta\); \textbf{No} marks one not shown to hold.}
        \label{tab:results-structures}
        \begin{tabular}{@{}llrrrc@{}}
        \toprule
        & & Family & Uniform-sample & & \\
        Operation & Family & accuracy & accuracy & Difference & Holds \\
        \midrule
        Addition & Isolated carry & \(1.000\) & \(0.998\) & \est{\(+0.002\)}{\(0.000\)}{\(+0.004\)} & Yes \\
        \addlinespace[3pt]
         & Full-length carry & \(0.998\) & \(0.999\) & \est{\(-0.001\)}{\(-0.004\)}{\(+0.003\)} & Yes \\
        \addlinespace[4pt]
        Subtraction & Borrowing without crossing zero & \(0.990\) & \(0.965\) & \est{\(+0.025\)}{\(-0.021\)}{\(+0.071\)} & Yes \\
        \addlinespace[3pt]
         & Borrowing through zero & \(0.884\) & \(0.994\) & \est{\(-0.110\)}{\(-0.269\)}{\(+0.049\)} & \textbf{No} \\
        \addlinespace[4pt]
        Multiplication & Partial-product carry & \(1.000\) & \(1.000\) & \est{\(0.000\)}{\(0.000\)}{\(0.000\)} & Yes \\
        \addlinespace[3pt]
         & Running-total carry & \(0.980\) & \(0.903\) & \est{\(+0.077\)}{\(+0.027\)}{\(+0.128\)} & Yes \\
        \addlinespace[4pt]
        Division & Zero quotient & \(0.500\) & \(0.891\) & \est{\(-0.391\)}{\(-0.620\)}{\(-0.162\)} & \textbf{No} \\
        \addlinespace[3pt]
         & Internal quotient zero & \(0.856\) & \(0.854\) & \est{\(+0.002\)}{\(-0.035\)}{\(+0.039\)} & Yes \\
        \addlinespace[3pt]
         & Trailing quotient zero & \(0.878\) & \(0.831\) & \est{\(+0.047\)}{\(+0.013\)}{\(+0.081\)} & Yes \\
        \addlinespace[3pt]
         & Positive quotient, zero remainder & \(0.784\) & \(0.815\) & \est{\(-0.031\)}{\(-0.082\)}{\(+0.019\)} & \textbf{No} \\
        \bottomrule
        \end{tabular}
        \end{table}

    \subsection{Redesign}
    \label{app:results-third-round}

        Table~\ref{tab:results-configurations-round3} gives every configuration's results on addition and subtraction, and Table~\ref{tab:results-fov-predictions} the two predictions about the field of view.

        \begin{table}[!htbp]
        \centering
        \small
        \caption[Redesign results for every configuration]{Redesign results by configuration and operation: mean accuracy over runs with its \(95\%\) \(t\)-interval, the runs whose in-range accuracy reaches \(0.99\), and the scope, the largest \(L\) that the accuracy claim covers. Each variation is tested on the redesign's test sets. The main configuration's in-range results are the baseline's (Table~\ref{tab:results-configurations}), and its longer-length accuracy comes from its baseline agents on the redesign's test problems. The scope of 6 for 64 latents on addition rests on an accuracy at \(L=6\) that differs from the main configuration's by \(+0.047\) \([-0.015, +0.109]\).}
        \label{tab:results-configurations-round3}
        \setlength{\tabcolsep}{5pt}
        \begin{tabular}{@{}llrrrrr@{}}
        \toprule
        Configuration & Operation & Runs & In-range & Longer-length & Runs reaching \(0.99\) & Scope \\
        \midrule
        Main & Addition & 10 & \est{\(0.998\)}{\(0.997\)}{\(1.000\)} & \est{\(0.519\)}{\(0.478\)}{\(0.560\)} & 10~of~10 & 5 \\
        \addlinespace[3pt]
         & Subtraction & 10 & \est{\(0.986\)}{\(0.973\)}{\(0.999\)} & \est{\(0.502\)}{\(0.479\)}{\(0.525\)} & 6~of~10 & 5 \\
        \addlinespace[4pt]
        Staged curriculum & Addition & 10 & \est{\(0.998\)}{\(0.997\)}{\(1.000\)} & \est{\(0.516\)}{\(0.450\)}{\(0.582\)} & 10~of~10 & 5 \\
        \addlinespace[3pt]
         & Subtraction & 10 & \est{\(0.993\)}{\(0.989\)}{\(0.998\)} & \est{\(0.477\)}{\(0.433\)}{\(0.521\)} & 8~of~10 & 5 \\
        \addlinespace[4pt]
        No utterances & Addition & 10 & \est{\(0.982\)}{\(0.964\)}{\(0.999\)} & \est{\(0.491\)}{\(0.426\)}{\(0.555\)} & 5~of~10 & 5 \\
        \addlinespace[3pt]
         & Subtraction & 10 & \est{\(0.974\)}{\(0.955\)}{\(0.993\)} & \est{\(0.525\)}{\(0.476\)}{\(0.573\)} & 2~of~10 & 5 \\
        \addlinespace[4pt]
        \(5\times5\) view & Addition & 10 & \est{\(0.993\)}{\(0.988\)}{\(0.999\)} & \est{\(0.967\)}{\(0.947\)}{\(0.988\)} & 8~of~10 & 7 \\
        \addlinespace[3pt]
         & Subtraction & 10 & \est{\(0.991\)}{\(0.985\)}{\(0.996\)} & \est{\(0.904\)}{\(0.877\)}{\(0.930\)} & 6~of~10 & 6 \\
        \addlinespace[4pt]
        \(13\times13\) view & Addition & 10 & \est{\(0.998\)}{\(0.995\)}{\(1.000\)} & \est{\(0.088\)}{\(0.058\)}{\(0.118\)} & 9~of~10 & 5 \\
        \addlinespace[3pt]
         & Subtraction & 10 & \est{\(0.992\)}{\(0.985\)}{\(1.000\)} & \est{\(0.100\)}{\(0.056\)}{\(0.143\)} & 7~of~10 & 5 \\
        \addlinespace[4pt]
        64 latents & Addition & 10 & \est{\(0.997\)}{\(0.994\)}{\(1.000\)} & \est{\(0.570\)}{\(0.516\)}{\(0.624\)} & 9~of~10 & 6 \\
        \addlinespace[3pt]
         & Subtraction & 10 & \est{\(0.990\)}{\(0.977\)}{\(1.000\)} & \est{\(0.522\)}{\(0.478\)}{\(0.565\)} & 7~of~10 & 5 \\
        \addlinespace[4pt]
        Burn-in & Addition & 10 & \est{\(1.000\)}{\(0.999\)}{\(1.000\)} & \est{\(0.503\)}{\(0.392\)}{\(0.613\)} & 10~of~10 & 5 \\
        \addlinespace[3pt]
         & Subtraction & 10 & \est{\(0.987\)}{\(0.974\)}{\(1.000\)} & \est{\(0.493\)}{\(0.422\)}{\(0.564\)} & 7~of~10 & 5 \\
        \addlinespace[4pt]
        Whole episodes & Addition & 10 & \est{\(0.999\)}{\(0.998\)}{\(1.000\)} & \est{\(0.485\)}{\(0.371\)}{\(0.599\)} & 10~of~10 & 5 \\
        \addlinespace[3pt]
         & Subtraction & 10 & \est{\(0.992\)}{\(0.985\)}{\(0.999\)} & \est{\(0.521\)}{\(0.450\)}{\(0.593\)} & 6~of~10 & 5 \\
        \bottomrule
        \end{tabular}
        \end{table}

        \begin{table}[!htbp]
        \centering
        \small
        \caption[Predictions about the field of view]{The two predictions about the field of view, on the redesign's longer-length test problems, over 10 runs paired by seed: whether the main configuration is predicted to be less (\(<\)) or more (\(>\)) accurate than the variation at length \(L\), each configuration's mean accuracy there, and their difference, main configuration less variation, with its \(95\%\) \(t\)-interval. Differences are computed before rounding.}
        \label{tab:results-fov-predictions}
        \begin{tabular}{@{}llrcrrr@{}}
        \toprule
        & & & Predicted & & & \\
        Variation & Operation & \(L\) & for main & Main & Variation & Difference \\
        \midrule
        \(5\times5\) view & Addition & 8 & \(<\) & \(0.005\) & \(0.957\) & \est{\(-0.952\)}{\(-0.980\)}{\(-0.923\)} \\
        \addlinespace[3pt]
         & Subtraction & 8 & \(<\) & \(0.016\) & \(0.866\) & \est{\(-0.849\)}{\(-0.884\)}{\(-0.815\)} \\
        \addlinespace[4pt]
        \(13\times13\) view & Addition & 7 & \(>\) & \(0.761\) & \(0.000\) & \est{\(+0.761\)}{\(+0.661\)}{\(+0.861\)} \\
        \addlinespace[3pt]
         & Subtraction & 7 & \(>\) & \(0.706\) & \(0.000\) & \est{\(+0.706\)}{\(+0.645\)}{\(+0.767\)} \\
        \bottomrule
        \end{tabular}
        \end{table}

        The trace check reruns the main configuration's and the \(5\times5\) view's agents on the redesign's test problems at \(L=8\) and records every action. For each unsolved problem, it finds the agent's opening walk and the first milestone that the agent never matches. The main configuration's agents leave \(3{,}343\) addition and \(1{,}966\) subtraction problems unsolved. Their opening walk matches the teacher's five cells on \(3{,}212\) and \(1{,}917\) of these and is never longer. Of their \(5{,}290\) first missed milestones, \(4{,}347\), or 82\%, fall in columns whose answers the teacher writes at offsets where it writes none in the formation range; at \(L=8\), these are the two leftmost columns, three and four cells left of the body, and on subtraction the column to their right as well. On 19 subtraction problems, the agent matches every milestone and then fails. The \(5\times5\) view's agents leave 151 and 277 problems unsolved; on 119 and 265 of them, the agent makes the teacher's first body move after the walk and departs from its work later. Under the \(5\times5\) view, the teacher writes no answer at \(L\leq8\) at an offset outside those of the formation range.

    \subsection{Control}
    \label{app:results-fourth-round}

        Table~\ref{tab:results-round4-tests} gives the control's comparisons, and Tables~\ref{tab:results-round4-length} and~\ref{tab:results-protected2} the intervals for Table~\ref{tab:results-by-length}.

        \begin{table}[!htbp]
        \centering
        \small
        \caption[Comparisons of the control]{Comparisons of the control at operand length \(L\), over 10 runs paired by seed, on the control's test problems: the mean accuracy of the configuration named first and of the one named second, and their difference, first less second, with its \(95\%\) \(t\)-interval. The last column says where the interval lies relative to zero. Differences are computed before rounding.}
        \label{tab:results-round4-tests}
        \setlength{\tabcolsep}{4pt}
        \begin{tabular}{@{}lllrrrl@{}}
        \toprule
        Comparison & Operation & \(L\) & First & Second & Difference & Interval \\
        \midrule
        \(5\times5\) against \(9\times9\), at \(3\times10^{-4}\) & Addition & 8 & \(0.922\) & \(0.003\) & \est{\(+0.919\)}{\(+0.866\)}{\(+0.972\)} & Above zero \\
        \addlinespace[3pt]
         & Subtraction & 8 & \(0.876\) & \(0.019\) & \est{\(+0.857\)}{\(+0.813\)}{\(+0.902\)} & Above zero \\
        \addlinespace[4pt]
        \(5\times5\) against \(9\times9\), at \(10^{-4}\) & Addition & 8 & \(0.948\) & \(0.000\) & \est{\(+0.948\)}{\(+0.922\)}{\(+0.974\)} & Above zero \\
        \addlinespace[3pt]
         & Subtraction & 8 & \(0.894\) & \(0.008\) & \est{\(+0.886\)}{\(+0.853\)}{\(+0.919\)} & Above zero \\
        \addlinespace[4pt]
        \(9\times9\): \(10^{-4}\) against \(3\times10^{-4}\) & Addition & 7 & \(0.302\) & \(0.741\) & \est{\(-0.439\)}{\(-0.637\)}{\(-0.242\)} & Below zero \\
        \addlinespace[3pt]
         & Subtraction & 7 & \(0.254\) & \(0.745\) & \est{\(-0.491\)}{\(-0.682\)}{\(-0.299\)} & Below zero \\
        \addlinespace[4pt]
         & Addition & 8 & \(0.000\) & \(0.003\) & \est{\(-0.003\)}{\(-0.007\)}{\(+0.001\)} & Includes zero \\
        \addlinespace[3pt]
         & Subtraction & 8 & \(0.008\) & \(0.019\) & \est{\(-0.011\)}{\(-0.037\)}{\(+0.014\)} & Includes zero \\
        \addlinespace[4pt]
        \(9\times9\): trained longer against main & Addition & 8 & \(0.003\) & \(0.003\) & \est{\(0.000\)}{\(-0.005\)}{\(+0.005\)} & Includes zero \\
        \addlinespace[3pt]
         & Subtraction & 8 & \(0.022\) & \(0.019\) & \est{\(+0.004\)}{\(-0.015\)}{\(+0.023\)} & Includes zero \\
        \bottomrule
        \end{tabular}
        \end{table}

        \begin{table}[!htbp]
        \centering
        \small
        \caption[Accuracy by length on the control's test problems]{Accuracy at \(L=6\) to \(8\) on the control's test problems: the mean over 10 runs with its \(95\%\) \(t\)-interval. The main configuration's agents are those of the baseline, and the \(5\times5\) view's at \(10^{-4}\) those of the redesign. In range, the \(9\times9\) view at \(10^{-4}\) reaches \(0.996\) on addition and \(0.631\) on subtraction, and the \(5\times5\) view at \(3\times10^{-4}\) reaches \(0.996\) on both.}
        \label{tab:results-round4-length}
        \begin{tabular}{@{}llrrr@{}}
        \toprule
        Operation & Field of view, learning rate & \(L=6\) & \(L=7\) & \(L=8\) \\
        \midrule
        Addition & \(9\times9\), \(3\times10^{-4}\) (main) & \est{\(0.924\)}{\(0.855\)}{\(0.992\)} & \est{\(0.741\)}{\(0.631\)}{\(0.850\)} & \est{\(0.003\)}{\(0.000\)}{\(0.007\)} \\
        \addlinespace[3pt]
         & \(5\times5\), \(10^{-4}\) & \est{\(0.980\)}{\(0.965\)}{\(0.994\)} & \est{\(0.970\)}{\(0.957\)}{\(0.983\)} & \est{\(0.948\)}{\(0.922\)}{\(0.974\)} \\
        \addlinespace[3pt]
         & \(5\times5\), \(3\times10^{-4}\) & \est{\(0.976\)}{\(0.958\)}{\(0.994\)} & \est{\(0.947\)}{\(0.910\)}{\(0.983\)} & \est{\(0.922\)}{\(0.869\)}{\(0.975\)} \\
        \addlinespace[3pt]
         & \(9\times9\), \(10^{-4}\) & \est{\(0.826\)}{\(0.713\)}{\(0.940\)} & \est{\(0.302\)}{\(0.075\)}{\(0.529\)} & \est{\(0.000\)}{\(0.000\)}{\(0.000\)} \\
        \addlinespace[3pt]
         & \(9\times9\), main trained longer & \est{\(0.900\)}{\(0.828\)}{\(0.973\)} & \est{\(0.762\)}{\(0.650\)}{\(0.874\)} & \est{\(0.003\)}{\(0.000\)}{\(0.007\)} \\
        \addlinespace[4pt]
        Subtraction & \(9\times9\), \(3\times10^{-4}\) (main) & \est{\(0.896\)}{\(0.869\)}{\(0.922\)} & \est{\(0.745\)}{\(0.667\)}{\(0.823\)} & \est{\(0.019\)}{\(0.000\)}{\(0.038\)} \\
        \addlinespace[3pt]
         & \(5\times5\), \(10^{-4}\) & \est{\(0.941\)}{\(0.914\)}{\(0.968\)} & \est{\(0.912\)}{\(0.881\)}{\(0.943\)} & \est{\(0.894\)}{\(0.865\)}{\(0.922\)} \\
        \addlinespace[3pt]
         & \(5\times5\), \(3\times10^{-4}\) & \est{\(0.945\)}{\(0.924\)}{\(0.966\)} & \est{\(0.904\)}{\(0.867\)}{\(0.941\)} & \est{\(0.876\)}{\(0.833\)}{\(0.920\)} \\
        \addlinespace[3pt]
         & \(9\times9\), \(10^{-4}\) & \est{\(0.500\)}{\(0.250\)}{\(0.750\)} & \est{\(0.254\)}{\(0.081\)}{\(0.428\)} & \est{\(0.008\)}{\(0.000\)}{\(0.019\)} \\
        \addlinespace[3pt]
         & \(9\times9\), main trained longer & \est{\(0.757\)}{\(0.634\)}{\(0.879\)} & \est{\(0.591\)}{\(0.402\)}{\(0.781\)} & \est{\(0.022\)}{\(0.000\)}{\(0.045\)} \\
        \bottomrule
        \end{tabular}
        \end{table}

        \begin{table}[!htbp]
        \centering
        \small
        \caption[Accuracy on the second holdout]{Accuracy on the second holdout at each operand length \(L\): the mean over 10 runs with its \(95\%\) \(t\)-interval; a value without an interval is the same in every run. The main configuration's agents are those of the baseline, and the \(5\times5\) view's at \(10^{-4}\) those of the redesign.}
        \label{tab:results-protected2}
        \begin{tabular}{@{}llrrrr@{}}
        \toprule
        Operation & Field of view, learning rate & \(L=9\) & \(L=10\) & \(L=11\) & \(L=12\) \\
        \midrule
        Addition & \(9\times9\), \(3\times10^{-4}\) (main) & \(0.000\) & \(0.000\) & \(0.000\) & \(0.000\) \\
        \addlinespace[3pt]
         & \(5\times5\), \(10^{-4}\) & \est{\(0.946\)}{\(0.916\)}{\(0.975\)} & \est{\(0.929\)}{\(0.890\)}{\(0.967\)} & \est{\(0.920\)}{\(0.877\)}{\(0.962\)} & \est{\(0.905\)}{\(0.856\)}{\(0.954\)} \\
        \addlinespace[3pt]
         & \(5\times5\), \(3\times10^{-4}\) & \est{\(0.902\)}{\(0.835\)}{\(0.968\)} & \est{\(0.871\)}{\(0.777\)}{\(0.965\)} & \est{\(0.860\)}{\(0.762\)}{\(0.959\)} & \est{\(0.837\)}{\(0.730\)}{\(0.943\)} \\
        \addlinespace[3pt]
         & \(9\times9\), \(10^{-4}\) & \(0.000\) & \(0.000\) & \(0.000\) & \(0.000\) \\
        \addlinespace[4pt]
        Subtraction & \(9\times9\), \(3\times10^{-4}\) (main) & \est{\(0.001\)}{\(0.000\)}{\(0.003\)} & \(0.000\) & \(0.000\) & \(0.000\) \\
        \addlinespace[3pt]
         & \(5\times5\), \(10^{-4}\) & \est{\(0.842\)}{\(0.798\)}{\(0.887\)} & \est{\(0.798\)}{\(0.752\)}{\(0.845\)} & \est{\(0.767\)}{\(0.704\)}{\(0.831\)} & \est{\(0.746\)}{\(0.688\)}{\(0.804\)} \\
        \addlinespace[3pt]
         & \(5\times5\), \(3\times10^{-4}\) & \est{\(0.824\)}{\(0.763\)}{\(0.885\)} & \est{\(0.775\)}{\(0.710\)}{\(0.841\)} & \est{\(0.760\)}{\(0.677\)}{\(0.844\)} & \est{\(0.747\)}{\(0.658\)}{\(0.836\)} \\
        \addlinespace[3pt]
         & \(9\times9\), \(10^{-4}\) & \est{\(0.001\)}{\(0.000\)}{\(0.003\)} & \(0.000\) & \(0.000\) & \(0.000\) \\
        \bottomrule
        \end{tabular}
        \end{table}

\end{document}